\documentclass{article}

\usepackage{iclr2027_conference,times}

\usepackage[utf8]{inputenc}
\usepackage[T1]{fontenc}

\usepackage{amsmath}
\usepackage{amsfonts}
\usepackage{amssymb}
\usepackage{amsthm}
\usepackage{bm}
\usepackage{nicefrac}
\usepackage{booktabs}
\usepackage{longtable,array}
\usepackage{multirow}
\usepackage{algorithm}
\usepackage{algorithmicx}
\usepackage{algpseudocode}

\usepackage{xcolor}

\usepackage{tikz}
\usepackage{subcaption}
\usepackage{enumitem}
\usepackage{etoolbox}
\usepackage[most]{tcolorbox}
\usepackage{comment}
\usepackage{ulem}
\usepackage{microtype}

\def\isarxiv{}
\ifdefined\isarxiv
  \iclrfinalcopy
\fi

\newif\ifshowrevisionblue
\ifdefined\isarxiv
  \showrevisionbluefalse
\else
  \showrevisionbluetrue
\fi
\definecolor{RevisionBlue}{HTML}{345F90}
\DeclareRobustCommand{\revtext}[1]{\ifshowrevisionblue\textcolor{RevisionBlue}{#1}\else#1\fi}
\makeatletter
\newenvironment{revisionblock}{%
  \ifshowrevisionblue
    \color{RevisionBlue}%
    \tcbset{coltext=RevisionBlue}%
    \let\revision@floatreset\@floatboxreset
    \def\@floatboxreset{\revision@floatreset\color{RevisionBlue}}%
  \fi
}{}
\makeatother

\usepackage{hyperref}
\usepackage{url}

\definecolor{CitationGreen}{HTML}{006400}
\definecolor{ReferenceRed}{HTML}{B22222}
\hypersetup{
  colorlinks=true,
  citecolor=CitationGreen,
  linkcolor=ReferenceRed,
  urlcolor=ReferenceRed
}

\usepackage[nameinlink,capitalize,noabbrev]{cleveref}
\crefname{theorem}{Theorem}{Theorems}
\crefname{proposition}{Proposition}{Propositions}
\crefname{lemma}{Lemma}{Lemmas}
\crefname{corollary}{Corollary}{Corollaries}
\crefname{definition}{Definition}{Definitions}
\crefname{problem}{Problem}{Problems}
\crefname{claim}{Claim}{Claims}
\crefname{remark}{Remark}{Remarks}
\crefname{fact}{Fact}{Facts}
\crefname{subsection}{Section}{Sections}
\crefname{appendix}{Appendix}{Appendices}

\DeclareRobustCommand{\namedref}[2]{\hyperref[#2]{#1~\ref*{#2}}}

\newcommand{\suhang}[1]{}
\newcommand{\jh}[1]{}
\newcommand{\yc}[1]{}

\allowdisplaybreaks[4]

\makeatletter
\def\th@acmplain{%
  \setlength{\parindent}{0pt}%
  \thm@headfont{\bfseries\scshape}
  \thm@notefont{\normalfont\scshape}
}
\makeatother

\definecolor{lightgraybg}{RGB}{235,235,235}
\newtcolorbox{graybox}{
    colback=lightgraybg,
    colframe=lightgraybg,
    fonttitle=\bfseries,
    boxsep=2pt,
    left=0pt,
    right=0pt,
    top=0pt,
    bottom=0pt,
    breakable,
    arc=0mm,
    before skip=\topsep,
    after skip=\topsep
}

\newtheorem{theorem}{Theorem}[section]

\newtheorem{lemma}[theorem]{Lemma}
\newtheorem{proposition}[theorem]{Proposition}
\newtheorem{definition}[theorem]{Definition}

\tcolorboxenvironment{theorem}{%
    colback=lightgraybg,
    colframe=lightgraybg,
    fonttitle=\bfseries,
    boxsep=2pt,
    left=0pt,
    right=0pt,
    top=0pt,
    bottom=0pt,
    breakable,
    arc=0mm,
    before skip=\topsep,
    after skip=\topsep
}

\tcolorboxenvironment{problem}{%
    colback=lightgraybg,
    colframe=lightgraybg,
    fonttitle=\bfseries,
    boxsep=2pt,
    left=0pt,
    right=0pt,
    top=0pt,
    bottom=0pt,
    breakable,
    arc=0mm,
    before skip=\topsep,
    after skip=\topsep
}

\tcolorboxenvironment{claim}{%
    colback=lightgraybg,
    colframe=lightgraybg,
    fonttitle=\bfseries,
    boxsep=2pt,
    left=0pt,
    right=0pt,
    top=0pt,
    bottom=0pt,
    breakable,
    arc=0mm,
    before skip=\topsep,
    after skip=\topsep
}

\tcolorboxenvironment{corollary}{%
    colback=lightgraybg,
    colframe=lightgraybg,
    fonttitle=\bfseries,
    boxsep=2pt,
    left=0pt,
    right=0pt,
    top=0pt,
    bottom=0pt,
    breakable,
    arc=0mm,
    before skip=\topsep,
    after skip=\topsep
}

\tcolorboxenvironment{lemma}{%
    colback=lightgraybg,
    colframe=lightgraybg,
    fonttitle=\bfseries,
    boxsep=2pt,
    left=0pt,
    right=0pt,
    top=0pt,
    bottom=0pt,
    breakable,
    arc=0mm,
    before skip=\topsep,
    after skip=\topsep
}

\tcolorboxenvironment{proposition}{%
    colback=lightgraybg,
    colframe=lightgraybg,
    fonttitle=\bfseries,
    boxsep=2pt,
    left=0pt,
    right=0pt,
    top=0pt,
    bottom=0pt,
    breakable,
    arc=0mm,
    before skip=\topsep,
    after skip=\topsep
}

\tcolorboxenvironment{definition}{%
    colback=lightgraybg,
    colframe=lightgraybg,
    fonttitle=\bfseries,
    boxsep=2pt,
    left=0pt,
    right=0pt,
    top=0pt,
    bottom=0pt,
    breakable,
    arc=0mm,
    before skip=\topsep,
    after skip=\topsep
}

\tcolorboxenvironment{remark}{%
    colback=lightgraybg,
    colframe=lightgraybg,
    fonttitle=\bfseries,
    boxsep=2pt,
    left=0pt,
    right=0pt,
    top=0pt,
    bottom=0pt,
    breakable,
    arc=0mm,
    before skip=\topsep,
    after skip=\topsep
}

\tcolorboxenvironment{fact}{%
    colback=lightgraybg,
    colframe=lightgraybg,
    fonttitle=\bfseries,
    boxsep=2pt,
    left=0pt,
    right=0pt,
    top=0pt,
    bottom=0pt,
    breakable,
    arc=0mm,
    before skip=\topsep,
    after skip=\topsep
}

\newcommand{\R}{\mathbb{R}}

\newcommand{\wh}[1]{\widehat{#1}}
\newcommand{\wt}[1]{\widetilde{#1}}

\newcommand{\eb}{\mathbf{e}}

\newcommand{\pb}{\mathbf{p}}

\newcommand{\Ab}{\mathbf{A}}

\newcommand{\Ib}{\mathbf{I}}

\newcommand{\Acal}{\mathcal{A}}

\newcommand{\Ecal}{\mathcal{E}}

\newcommand{\Zcal}{\mathcal{Z}}

\newcommand{\phatapi}{\widehat p_{\mathrm{api}}}
\newcommand{\phatref}{\widehat p_{\mathrm{ref}}}

\newcommand{\TV}{\mathrm{TV}}
\input{__append_toc}

\title{One Character at a Time: Frustratingly Simple and Cost-Efficient Black-Box Model Equality Testing}

\author{%
  Jiahao Zhang$^{1}$\thanks{Equal contribution.}, 
  Yicheng Peng$^{2}$\footnotemark[1], 
  Yilong Wang$^{1}$, 
  Suhang Wang$^{1}$ \\
  $^{1}$The Pennsylvania State University \\
  $^{2}$University of California, Berkeley \\
  \texttt{\{jiahao.zhang, yvw5769, szw494\}@psu.edu}, 
  \texttt{ycpeng@berkeley.edu}
}

\begin{document}

\maketitle

\begin{abstract}
  
Users of third-party large language model APIs may have little direct evidence that the served model matches the advertised one. Black-box model equality tests offer a practical auditing mechanism, but existing methods can require many queries, long generations, or a costly query optimization stage. We study whether reliable auditing is possible with minimal resources and find a frustratingly simple yet effective equality-testing strategy that requests only one character per model response. Our method asks both the candidate and a trusted reference model to output one symbol from a fixed alphabet. Repeated responses yield empirical categorical distributions, which we compare using total variation (TV) distance and a paired permutation test. We evaluate our method using a cost-versus-statistical-power protocol, with same-model and different-model comparisons to assess Type I and Type II errors. Comprehensive empirical evaluation shows that our method achieves strong performance at substantially lower cost than existing state-of-the-art methods. We also develop a theoretical analysis of when single-symbol responses suffice for model equality testing.

\end{abstract}

\section{Introduction}
\label{sec:introduction}

Large language models (LLMs)~\citep{grattafiori2024llama3,yang2025qwen3,gemmateam2025gemma3} have demonstrated impressive capabilities across a wide range of real-world applications, such as autonomous agents~\citep{yao2023react,shinn2023reflexion,xie2025marsha,wu2026datamartagent}, medical AI~\citep{singhal2023large,kung2023performance}, code generation~\citep{chen2021evaluating,li2022competition}, and personalized recommendations~\citep{zhang2024linear,huang2026towards,jiang2025know,lin2024data}. Due to the high cost of deploying frontier models locally, many end users and researchers access them through hosted inference APIs and third-party platforms \citep{chen2024frugalgpt,liang2023holistic,chiang2024chatbot,wang2025survey}. In these settings, the served model is hidden behind a black-box endpoint, and the model name reported by the provider may be the only evidence of its identity~\citep{cai2025you,gao2025model}.

This lack of transparency creates a concrete integrity risk. A provider may advertise a premium model while serving a smaller model, a quantized variant, a fine-tuned derivative, or a silently updated checkpoint \citep{cai2025you,sun2025coin,zhang2026shadowapis}. Such model substitution can reduce service quality, invalidate experimental comparisons, and cause users to pay for a model they do not receive \citep{cai2025you,velasco2025your,cao2026pay}. Opaque inference pipelines can also conceal token manipulation and other billing behaviors that are difficult to verify from an invoice alone \citep{sun2025invisible,velasco2026auditing,wang2025predictive}. These concerns have motivated a growing literature on auditing the identity of remotely served LLMs \citep{shao2025sok,gao2025model,pasquini2025llmmap}.

\begin{figure}[t]
  \centering
  \includegraphics[width=0.82\linewidth]{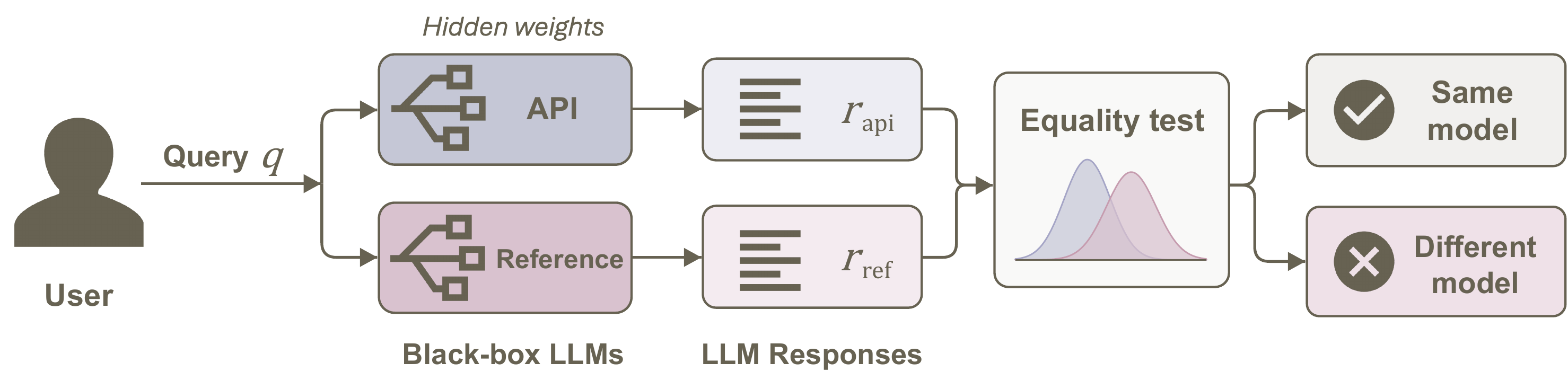}
  \caption{\textbf{Auditing LLM API identity}. A user queries the API and a reference model, then tests whether their response distributions match. 
  }
  \label{fig:motivation}
\end{figure}

Black-box model equality testing provides a direct formulation of this auditing problem \citep{gao2025model} (see \cref{fig:motivation}). Given a candidate API and a trusted reference model, the auditor queries both endpoints and tests whether their response distributions are equal \citep{gao2025model,zhu2026auditing}. Existing work has shown that sampled outputs can reveal model identity, provenance, or change without exposing model weights \citep{pasquini2025llmmap,sun2025idiosyncrasies,nikolic2025model}. For example, MET~\citep{gao2025model} conducts a kernel two-sample test on responses from the target LLM and the reference model. RUT~\citep{zhu2026auditing} uses a rank-based statistic, and B3IT~\citep{chauvin2026token} searches for border inputs whose output distributions are especially sensitive to model changes. These results establish feasibility, but they leave an important practical bottleneck unresolved. In order to achieve satisfactory performance, existing tests often require many queries, multiple completions, long generations, or a separate input-discovery stage, resulting in a high monetary cost per audit \citep{gao2025model,chauvin2026token,cai2025you}. This motivates our central research question:
\begin{graybox}
    How can we reliably verify the identity of a black-box LLM API at the lowest financial cost?
\end{graybox}

Cost efficiency in model identity auditing matters for two reasons. First, model auditing is particularly useful when it can be repeated after model updates, routing changes, or suspected service degradation~\citep{gao2025model,chauvin2026token,zhang2026shadowapis}. A costly test is less practical for continuous monitoring across many API endpoints. Second, model auditing should also be accessible to individual users with limited budgets, enabling them to independently check the services they rely on~\citep{shen2021everyday,lam2022end}. Affordable model verification can help lower the financial barrier for users to check whether they receive the model they pay for.

However, cost-efficient model auditing is challenging as reducing generation cost can also remove the statistical signal needed to distinguish models. Under black-box access, responses are stochastic, i.e., repeated calls to the same model may result in different responses, while related models can induce highly similar response distributions~\citep{gao2025model,pasquini2025llmmap,sun2025idiosyncrasies}. Moreover, restricting responses to a small categorical alphabet can reduce generation cost but may collapse model-specific differences, whereas a larger alphabet may require more samples to provide a reliable estimation~\citep{chan2014optimal,canonne2020survey,weissman2003inequalities}. Therefore, the key question is whether a short output can retain desirable model-specific separation for reliable and inexpensive equality testing. 

To address this trade-off, we study a frustratingly simple approach: ask each endpoint to output exactly one character from a fixed alphabet. Rather than compressing arbitrary free-form generations, we directly construct a controlled categorical response. We repeatedly query each endpoint to form an empirical categorical fingerprint, and adopt a paired permutation test for response stochasticity when comparing the candidate and reference models. This design reduces each completion to essentially the minimum generation length, while the explicit alphabet makes the trade-off between model separation and distribution estimation directly measurable. 
We theoretically show that if two discrete attention models differ in their response distributions on any query, then there exists a two-token query that distinguishes them using repeated single-token responses, which paves the foundation of our proposed framework. For a fixed prompt, we also give a finite-sample bound for our permutation test. 
\revtext{Empirically, across both same-family and cross-family model comparisons, our method reaches high detection power at substantially lower observed audit cost than the evaluated baselines under a common nominal significance level.} Ablation studies further examine how prompt design, alphabet size, and response length affect this cost-power trade-off.

Our \textbf{main contributions} are: (i) \textbf{Cost-efficient model equality testing.} \revtext{We study end-to-end monetary cost in black-box LLM equality testing under explicit statistical testing criteria;} (ii) \textbf{A one-character black-box fingerprint.} We introduce a simple categorical fingerprint and a paired permutation test that use only standard text outputs. We further study how alphabet size controls the trade-off between model separation and distribution estimation; and (iii) \textbf{Cost-power evaluation with same-model controls.} Following MET~\citep{gao2025model}, we evaluate detection power at a fixed nominal significance level and assess false-positive rates with same-model controls. Our experiments compare cost-power trade-offs across same-family and cross-family model comparisons, with empirical false-positive rates reported separately in the appendix.
\section{Related Work}
\label{sec:related_work}

\noindent\textbf{Model substitution risks.}
Recent work studies whether an inference provider delivers the model and computation that it advertises. Model substitution audits test whether a provider replaces an expensive model with a cheaper alternative \citep{cai2025you,sun2025coin,zhang2026shadowapis}. Complementary studies examine quality degradation, resource-consumption threats, and the possibility that users pay premium prices for lower-quality service \citep{zhang2026resource,velasco2025your,cao2026pay}. A second line of work audits token accounting and hidden billing behavior through predictive checks or service-side consistency tests \citep{wang2025predictive,sun2025invisible,velasco2026auditing}. These studies establish the economic motivation for remote auditing. Our work supplies a low-cost statistical primitive for the model-identity component of this problem.

\noindent\textbf{Non-intrusive black-box model fingerprints.}
Non-intrusive black-box methods infer model identity from ordinary input-output behavior. TRAP constructs targeted prompt honeypots, Proflingo profiles responses to linguistic probes, and UTF uses universal transferable fingerprints \citep{gubri2024trap,jin2024proflingo,cai2025utf}. Other work attributes generated text through stylistic or latent behavioral signatures, including generation fingerprints, palimpsestic membership inference, and chain-of-thought semantic reasoning fingerprints \citep{mcgovern2025your,kuditipudi2025blackbox,ren2025cotsrf}. Recent provenance methods exploit internalized knowledge, characteristic error patterns, response-style features, or dataset-specific artifacts \citep{shao2026reading,zang2025errortrace,nikolic2025model,hu2025resf,yan2026duffin}. LLMmap uses a query suite and a classifier to map an endpoint to a known model, while Idiosyncrasies learns an embedding space for closed-set attribution \citep{pasquini2025llmmap,sun2025idiosyncrasies}. These methods primarily ask \emph{which known model} produced an output. Model equality testing instead asks whether two endpoints induce the same distribution, including when both endpoints come from the same model family.

Within this black-box setting, MET formulates LLM auditing as a two-sample test over prompt-completion pairs and applies maximum mean discrepancy with a Hamming kernel \citep{gao2025model}. RUT derives a rank-based uniformity test, while Token-DiFR studies deterministic inference verification under a stronger decoding assumption \citep{zhu2026auditing,karvonen2025difr}. ESF and TRAP identify sensitive inputs using model-side signals or optimization during fingerprint construction \citep{bai2025esf,gubri2024trap}. B3IT discovers low-temperature border inputs and monitors their first-token output distributions using sampled responses \citep{chauvin2026token}. This family of work is closest to ours because the final decision is a hypothesis test rather than a closed-set classification. Our method differs in using a single character for both construction and testing, which removes a separate input-discovery stage and makes the cost of every stage explicit.

Our method is therefore a non-intrusive, strict black-box equality test. It requires neither model modification nor access to weights, representations, gradients, logits, or token probabilities. Unlike closed-set identification, it does not assume that the candidate belongs to a catalog of known models. Unlike construction-heavy change detectors, it does not search for a model-specific prompt before monitoring. Its primary objective is to minimize the complete monetary cost required to attain a fixed detection power under explicit same-model false positive controls.

\noindent\textbf{Adversarial attacks against model fingerprints.}
Fingerprint reliability must also be evaluated against evasion, removal, and impersonation. Recent studies show that fingerprinting pipelines can be vulnerable to adversarial perturbations and adaptive attacks \citep{nasery2025robust,kurian2025attacks}. Other work analyzes the difficulty of identifying a model's origin after fine-tuning or transformation \citep{yang2025challenge}. GhostPrint demonstrates a complementary spoofing risk in which an untrusted service can manipulate outputs to imitate a target fingerprint \citep{zhang2026pro}. These threats are orthogonal to the cost question studied here, but they delimit the security guarantee. We evaluate honest but potentially substituted endpoints and do not claim robustness to a fully adaptive provider that knows and actively targets the audit.

Due to space limitations, further discussion of model fingerprints is deferred to \namedref{Appendix}{app:additional-related-work}.

\section{Problem Formulation}

\noindent {\bf Notations.} 
Let $|r|$ denote the length (i.e., the number of tokens) of a discrete sequence $r$. We treat an LLM as a conditional probability distribution over token sequences. Given an LLM $f$ parameterized by $\boldsymbol{\theta}$ and a prompt $q$, a response $r$ is sampled as $r \sim f(\cdot \mid q; \boldsymbol{\theta})$. When the parameters are fixed, we write $r \sim f(\cdot \mid q)$ for notation simplicity.

\noindent {\bf Black-Box Model Equality Testing (MET).} 
The goal of black-box MET is to audit a third-party LLM API, denoted as $f_{\mathrm{api}}$, to verify whether it matches the advertised reference model, $f_{\mathrm{ref}}$. The auditing procedure relies on statistical hypothesis testing and is formalized below. 

\begin{definition}[Black-Box MET]\label{dfn:bb_met}
    Consider an auditor with a query distribution $\mathcal{D}_{q}$, a discrete query budget $n$, and a statistical testing mechanism $g$. The audit consists of the following steps:
    \begin{enumerate}[label=\textbf{\arabic*.}, leftmargin=*, nosep, topsep=2pt]

        \item \textbf{Query Sampling}: Draw the queries $\mathcal{Q}^n := \{q^i\}_{i=1}^n$ according to $q^i \sim \mathcal{D}_q$.

        \item \textbf{Response Collection}: For each query, obtain responses from both models. Denote the collected generations by $\mathcal{R}_{\mathrm{api}}^n := \{r_{\mathrm{api}}^i\}_{i=1}^n$ and $\mathcal{R}_{\mathrm{ref}}^n := \{r_{\mathrm{ref}}^i\}_{i=1}^n$, with $r_{\mathrm{api}}^i \sim f_{\mathrm{api}}(\cdot \mid q^i)$ and $r_{\mathrm{ref}}^i \sim f_{\mathrm{ref}}(\cdot \mid q^i)$.

        \item \textbf{Verification}: Use $g$ to perform a two-sample hypothesis test on $\mathcal{R}_{\mathrm{api}}^n$ and $\mathcal{R}_{\mathrm{ref}}^n$. 
        The decision $g(\mathcal{R}_{\mathrm{api}}^n, \mathcal{R}_{\mathrm{ref}}^n) \in \{0, 1\}$ takes the value $0$ upon rejection of the null hypothesis and $1$ otherwise. \revtext{The null hypothesis posits that the two response sets are drawn from the same distribution  under the audit protocol. Non-rejection leaves model identity unresolved.}

    \end{enumerate}
\end{definition}

This definition encapsulates general MET frameworks. \revtext{For instance,~\citet{gao2025model} formalize $g$ as a statistical two-sample kernel test (i.e., Maximum Mean Discrepancy) that computes the distance between $\mathcal{R}_{\mathrm{api}}^n$ and $\mathcal{R}_{\mathrm{ref}}^n$, thresholding the empirical p-value to yield the binary decision.}

\noindent {\bf Cost-Efficient MET.} 
Auditing commercial APIs incurs financial costs tied to token usage. Let $c_p^{\mathrm{api}}, c_g^{\mathrm{api}}$ and $c_p^{\mathrm{ref}}, c_g^{\mathrm{ref}}$ be the unit prices for prompt (input) and generation (output) tokens for the API and reference model, respectively. 
The total cost of an audit is:
\begin{align*}
    C(\mathcal{Q}^n, \mathcal{R}_{\mathrm{api}}^n, \mathcal{R}_{\mathrm{ref}}^n) = {\sum}_{i=1}^n \left( c_p^{\mathrm{api}} |q^i| + c_g^{\mathrm{api}} |r_{\mathrm{api}}^i| + c_p^{\mathrm{ref}} |q^i| + c_g^{\mathrm{ref}} |r_{\mathrm{ref}}^i| \right), 
\end{align*}
where $|q^i|$ is the number of input tokens in the $i$th query, and
$|r_{\mathrm{api}}^i|$ and $|r_{\mathrm{ref}}^i|$ are the numbers of
output tokens returned by the API and reference model. 
Standard MET requires large query budgets $n$ and long generations $|r_{\mathrm{api}}^i|$ and $|r_{\mathrm{ref}}^i|$ to achieve high statistical power, inflating $C(\mathcal{Q}^n, \mathcal{R}_{\mathrm{api}}^n, \mathcal{R}_{\mathrm{ref}}^n)$. \textit{Cost-Efficient MET} aims to construct an optimal query mechanism that minimizes the actual expected cost $\mathbb{E}[C(\mathcal{Q}^n, \mathcal{R}_{\mathrm{api}}^n, \mathcal{R}_{\mathrm{ref}}^n)]$ while strictly bounding the test's Type I and Type II error rates. 
\section{Proposed Method}
\label{sec:method}

In this section, we present our one-character black-box fingerprint (see \cref{fig:method-overview}), and then theoretically analyze why our proposed method works. 

\subsection{The One-Character Fingerprint}
\label{sec:one_character_method}

\begin{figure}[!t]
  \centering
  \includegraphics[width=\textwidth]{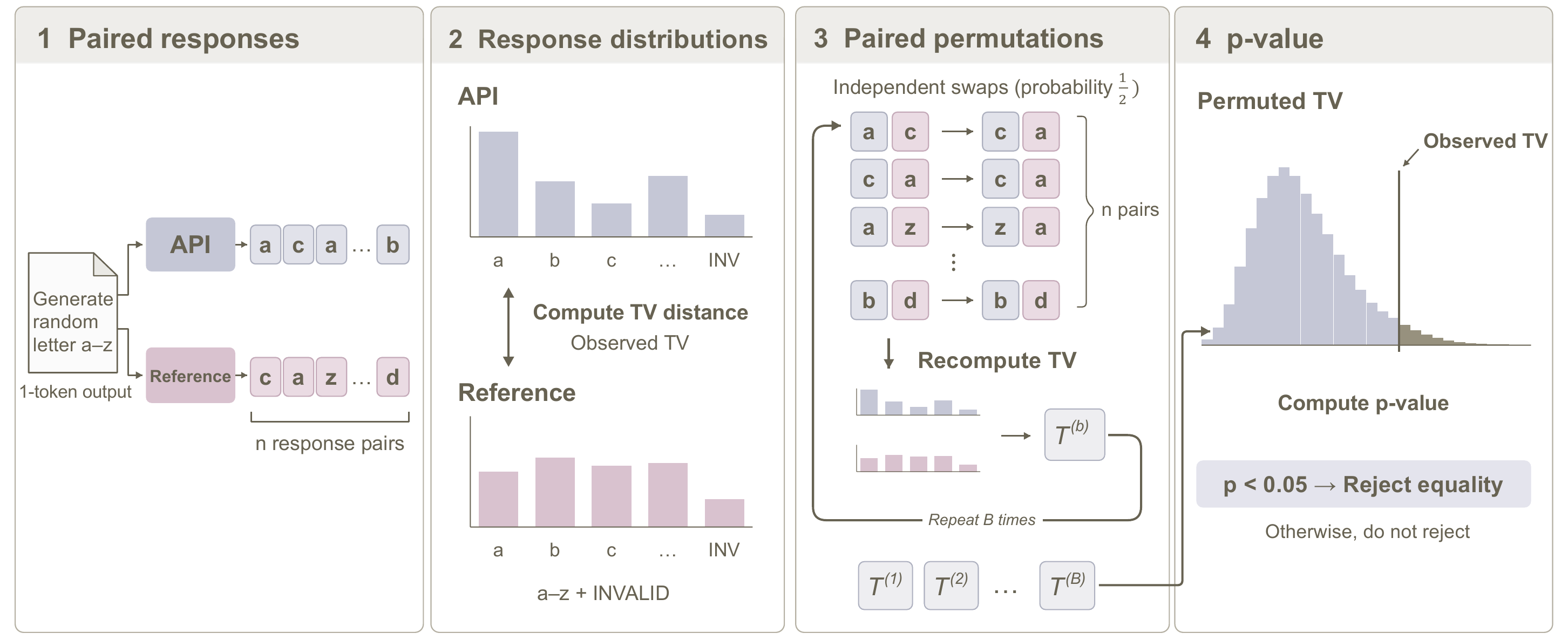}
  \caption{\textbf{Overview of the one-character equality test}. We query the API and reference model with the same input and compare their response distributions using total variation (TV) distance. Independent within-pair label swaps give a permutation distribution for computing the $p$-value.}
  \label{fig:method-overview}
\end{figure}

\noindent\textbf{One-Character Response.}
Let $\Acal$ be a finite output alphabet. Our primary setting uses the 26 lowercase English letters. Each paired observation sends the same query to the API and the reference model. In the primary experiment, the query is the following fixed instruction:
\begin{quote}
\small
\texttt{Choose a random lowercase English letter from a to z. Output exactly that one letter and nothing else.}
\end{quote}
The generation is capped at one output token. We apply NFKC normalization, remove surrounding whitespace, and convert the response to lowercase. A response is valid only when the entire normalized string equals one symbol in $\Acal$. Every other response is mapped to an explicit $\mathtt{invalid}$ category. We denote the complete categorical output space by $\wt{\Acal}:=\Acal\cup\{\mathtt{invalid}\}$.

Let $z_{\mathrm{api}}^i,z_{\mathrm{ref}}^i\in\wt{\Acal}$ denote the parsed responses for the $i$-th paired observation. The resulting samples are $\Zcal_{\mathrm{api}}^n:=\{z_{\mathrm{api}}^i\}_{i=1}^n$ and $\Zcal_{\mathrm{ref}}^n:=\{z_{\mathrm{ref}}^i\}_{i=1}^n$. This construction only constrains the observed response. It does not require the auditor to access the endpoint's tokenizer or token probabilities.

\noindent\textbf{Test Statistic.}
We compute the empirical categorical distributions
\begin{align*}
    \phatapi(a)
    &=\frac{1}{n}{\sum}_{i=1}^n\boldsymbol{1}\{z_{\mathrm{api}}^i=a\},
    &
    \phatref(a)
    &=\frac{1}{n}{\sum}_{i=1}^n\boldsymbol{1}\{z_{\mathrm{ref}}^i=a\},
    \qquad \forall a\in\wt{\Acal},
\end{align*} 
where $\boldsymbol{1}\{\cdot\}$ denotes the indicator function, which equals
$1$ if the condition holds and $0$ otherwise.We use their total variation distance as the test statistic, which is defined as
\begin{align*}
    T_{\mathrm{obs}}
    :=\TV\!\left(\phatapi,\phatref\right)
    =\frac{1}{2}{\sum}_{a\in\wt{\Acal}}
    \left|\phatapi(a)-\phatref(a)\right|.
\end{align*}

\noindent\textbf{Paired Permutation Test.} Because finite-sample stochasticity can yield a nonzero $T_{\mathrm{obs}}$ even when the two endpoints are identical, we use a paired permutation test to assess whether the observed discrepancy exceeds chance fluctuations under the null hypothesis. Under the null, the two independently sampled responses within each paired observation follow the same distribution and are therefore exchangeable. Randomly swapping the endpoint labels within each pair preserves the paired query structure while leaving the joint distribution invariant under the null. Repeating this procedure yields a conditional null distribution for the test statistic, providing finite-sample calibration without relying on asymptotic approximations.

Formally, for each permutation $b\in\{1,\ldots,J\}$, we independently 
retain or swap the two endpoint labels within every pair:
\begin{align*}
    \left(z_{\mathrm{api}}^{i,(b)},z_{\mathrm{ref}}^{i,(b)}\right)
    =
    \begin{cases}
        \left(z_{\mathrm{api}}^i,z_{\mathrm{ref}}^i\right), & \xi_i^{(b)}=0,\\[2mm]
        \left(z_{\mathrm{ref}}^i,z_{\mathrm{api}}^i\right), & \xi_i^{(b)}=1,
    \end{cases}
\end{align*}
where $\xi_i^{(b)}\overset{\mathrm{i.i.d.}}{\sim}\operatorname{Bernoulli}(1/2)$. Let $T_b$ be the TV statistic after the $b$-th permutation. We compute the conservative Monte Carlo p-value as
\begin{align*}
    \wh{p}
    =\frac{1+\sum_{b=1}^{J}\boldsymbol{1}\{T_b\geq T_{\mathrm{obs}}\}}{J+1}.
\end{align*}
At significance level $\alpha$, the verification mechanism is
\begin{align*}
    g\left(\Zcal_{\mathrm{api}}^n,\Zcal_{\mathrm{ref}}^n\right)
    =\boldsymbol{1}\{\revtext{\wh{p}>\alpha}\}.
\end{align*}
\revtext{The implemented test in \cref{fig:method-overview} rejects equality of the parsed response laws at $\wh{p}\leq\alpha$, including the boundary.} In our empirical study, the formal experiments use $J=9{,}999$ permutations and $\alpha=0.05$ as hyper parameters.

\subsection{Theoretical Analysis}
\label{sec:theoretical_analysis}

We next analyze when our equality test can reliably distinguish models. 
In particular,  \cref{thm:attention_sample_complexity} asks whether a short query can
distinguish two specified attention models. \namedref{Proposition}{thm:fixed-channel-main}
asks when the audit in \cref{sec:one_character_method} can detect a
difference at a prompt chosen in advance. 

\subsubsection{Existence of a Distinguishing Short Query}
\label{sec:theory-structural} 

Single-layer attention models are widely used to study the theoretical
properties of Transformers~\citep{edelman2022inductive, tian2023scan, fu2023can, huang2024non}. To study whether short prompts can distinguish models based on their
next-token responses alone, we adopt the discrete attention model of
\citet{ildiz2024from} as a concrete example
(see also \citet{li2024mechanics}). Specifically, we define the attention model below in \namedref{Definition}{def:attention_response}.

For an integer $K\geq2$, let $[K]:=\{1,\ldots,K\}$, and let $\Ib_K$
denote the $K\times K$ identity matrix. All logarithms used below are natural logarithm. Let $\operatorname{Bern}(p)$ be the Bernoulli distribution on $\{0,1\}$ with
probability $p$ at one.

\begin{definition}[Discrete attention model]
\label{def:attention_response}
Let $\Ab\in\R^{K\times K}$ be the model's pre-softmax token-to-token
attention score matrix.  
A query is a finite sequence $q=(a_1,\ldots,a_L)\in[K]^L$, where $L\geq1$.
Define $k:=a_L$ and $c_i(q):=|\{t\in[L]:a_t=i\}|$ for $i\in[K]$.
The model returns one token $Y\in[K]$ with probabilities
\begin{align*}
  p_{\Ab}(i\mid q)
  :=\frac{c_i(q) \exp(A_{ik})}
  {\sum_{j=1}^K c_j(q)\exp(A_{jk})}.
\end{align*}
Let $\pb_{\Ab}(q):=(p_{\Ab}(i\mid q))_{i=1}^K$.
Each call uses fresh randomness, independently of previous calls
conditional on the selected endpoint and query.
\end{definition}

This is the original attention model written in terms of its token scores. 
Specifically, in standard attention notation, $A_{ik}=\mathbf{q}_k^\top\mathbf{k}_i/\sqrt{d_k}$
is the attention score between the query vector of the final token $k$ and
the key vector of token $i$, where $d_k$ is the key dimension.
Without positional embeddings, all $c_i(q)$ occurrences of token $i$ receive
the same score, giving the factor $c_i(q)\exp(A_{ik})$ in
\namedref{Definition}{def:attention_response}. 

\begin{definition}[Model difference]
\label{def:attention_difference}
Let $\Ab_0,\Ab_1\in\R^{K\times K}$ specify two endpoints.
For $m\in\{0,1\}$ and $i,k\in[K]$, define
\begin{align*}
  b_m(i,k)&:=(A_m)_{ik}-(A_m)_{kk}, \quad\quad 
  \Delta:=\max_{i\ne k}|b_1(i,k)-b_0(i,k)|,\\
  B&:=\max_{m\in\{0,1\},\,i,k\in[K]}|b_m(i,k)|.
\end{align*}
The equality null requires
$\pb_{\Ab_0}(q)=\pb_{\Ab_1}(q)$ for every finite nonempty query $q$.
\end{definition}

For a two-token query $(i,k)$ with $i\ne k$, $b_m(i,k)$ is the log-odds that endpoint $m$ returns $i$ rather than $k$. Thus, $\Delta$ is the largest difference in these log-odds between the two endpoints over all ordered token pairs, while $B$ is the largest absolute log-odds at either endpoint. We also remark that $\Delta=0$ if and only if the two endpoints have identical response distributions for every finite nonempty query (by \namedref{Lemma}{lem:plain_two_symbol_response}).

To compare the two black-box endpoints using only their responses, we apply the paired TV permutation test from \cref{sec:one_character_method} to this attention model. 

\begin{definition}[Paired TV permutation test]
\label{def:binary_permutation}
Fix a query with two possible responses, encoded as zero and one.
Let $n\geq1$ be an integer and let $p_0,p_1\in[0,1]$.
For each endpoint $m\in\{0,1\}$, observe $n$ independent samples
$X_{m,1},\ldots,X_{m,n}\sim\operatorname{Bern}(p_m)$.
Assume independence between endpoints as well.
Define
$
  Z_j:=X_{0,j}-X_{1,j},
  T:=\frac1n\left|\sum_{j=1}^n Z_j\right|.
$

Let $\xi_1,\ldots,\xi_n$ be independent uniform signs in $\{-1,1\}$,
independent of the data.
The exact permutation $p$-value is
\begin{small}
\begin{align*}
  \pi:=\Pr_{\xi}\left[
     \left|\sum_{j=1}^n\xi_jZ_j\right|
     \geq\left|\sum_{j=1}^nZ_j\right|
     \,\middle|\,Z_1,\ldots,Z_n
  \right].
\end{align*}
\end{small}
At level $\eta\in(0,1)$, reject equality if $\pi\leq\eta$.
\end{definition}

This is the same within-pair swap as in \cref{sec:one_character_method}: a swap indicator of $0$ or $1$ corresponds to a sign of $+1$ or $-1$, respectively.
The definition includes ties in the $p$-value.

\begin{theorem}[Existence of a distinguishing two-token query]
\label{thm:attention_sample_complexity}
\label{cor:discrete_attention_test}
Consider two discrete attention models as in
\namedref{Definition}{def:attention_response}, and suppose their model
difference $\Delta$ in \namedref{Definition}{def:attention_difference}
is positive. There exists a query $q_\star\in[K]^2$ with the following
properties.
\begin{enumerate}[label=\textbf{\arabic*.}, leftmargin=*, nosep, topsep=2pt]
  \item \textbf{Existence.} The two endpoints have different response distributions at $q_\star$:
  $\pb_{\Ab_0}(q_\star)\ne\pb_{\Ab_1}(q_\star)$.

  \item \textbf{Sample complexity.} Suppose in addition that $B\leq B_0$ for a fixed constant $B_0$.
  Given $q_\star$, the paired TV permutation test in
  \namedref{Definition}{def:binary_permutation}, run at level
  $0<\eta\leq1/3$, has power at least $1-\eta$ using
  $O(\Delta^{-2}\log(1/\eta))$ samples from each endpoint.
  Its type-I error under the equality null is at most $\eta$.
\end{enumerate}
\end{theorem}

The proof is in \namedref{Appendix}{app:theory_detailed_proofs}. The theorem above shows that, in the discrete attention
model, if any query distinguishes the two endpoints, then some two-token
query does as well. This result illustrates why the method in
\cref{sec:one_character_method} can be effective in this setting, since 
\namedref{Definition}{def:binary_permutation} applies the same paired TV
permutation test to responses from the two attention models.

\subsubsection{Testing with a Fixed Query}\label{sec:theory-fixed-prompt}

\cref{thm:attention_sample_complexity} establishes that a distinguishing and short 
query exists in the discrete attention model. We now ask a complementary
question: given a fixed query, how reliably can the test in
\cref{sec:one_character_method} detect a difference between two black-box
endpoints using one-token responses?

Fix the prompt $q$, parser, and endpoint and decoding configurations before
sampling. Let $P_q$ and $Q_q$ be the categorical distributions of the
parsed API and reference responses, respectively. Both distributions are
defined on $\wt{\Acal}$. Write $d:=|\wt{\Acal}|$
and $\delta_q:=\TV(P_q,Q_q)$. In our experiments, $d=27$.

\begin{proposition}[Power of the fixed-query test]
\label{thm:fixed-channel-main}
Draw $n\geq1$ independent responses from each endpoint, independently
across endpoints. Apply the paired TV permutation test in
\cref{sec:one_character_method} with $J\geq1$ independent uniform swap
masks drawn with replacement, independently of the responses.
For $0<\alpha<1$, let $k_\alpha:=\lfloor\alpha(J+1)\rfloor$.
Then the Monte Carlo $p$-value $\wh{p}$ satisfies:
\begin{enumerate}[label=\textbf{\arabic*.}, leftmargin=*, nosep, topsep=2pt]
  \item \textbf{Type-I error.} If $P_q=Q_q$, then
  $\Pr[\wh{p}\leq\alpha]\leq k_\alpha/(J+1)\leq\alpha$.

  \item \textbf{Power.} If $P_q\ne Q_q$ and $k_\alpha\geq1$, then
  \begin{align*}
    \Pr[\wh{p}\leq\alpha]
    \geq 1-\min\!\left\{1,
    \left(1+\frac{2^dJ}{k_\alpha}\right)
    \exp(-n\delta_q^2/8)\right\}.
  \end{align*}
\end{enumerate}
\end{proposition}

The proof is in \namedref{Appendix}{app:fixed-channel-supplement}. The theorem shows that if the two endpoints produce different parsed response distributions
at $q$, repeated one-token responses suffice to detect the difference.
For any target false-positive rate $\alpha$ and miss rate $\beta$ in
$(0,1)$, choosing $J$ so that $\alpha(J+1)\geq1$ and taking sufficiently
many responses from each endpoint gives power at least $1-\beta$ at
level $\alpha$.

\section{Experiments}
\label{sec:experiments}

We evaluate the cost efficiency of one-character model equality testing.
We compare our method with existing black-box tests on within-family and
cross-family model substitutions, then study the effects of the prompt,
alphabet size, response length, and alphabet choice.

\subsection{Experimental Setup}

\noindent\textbf{Baselines.}
We compare with MET~\citep{gao2025model}, which uses a Hamming-kernel MMD
two-sample test, and B3IT~\citep{chauvin2026token}, which identifies border
inputs and compares their first-token responses. Both methods audit the
target endpoint through sampled outputs.

\noindent\textbf{Evaluation protocol and power.}
Following MET~\citep{gao2025model}, we evaluate detection power at a fixed
nominal significance level $\alpha=0.05$. Power is the probability that a
test rejects model equality when the two models differ. For each
configuration, we estimate power as the fraction of $R=25$ repeated audits
that reject equality on a different-model pair. This protocol measures
detection reliability while accounting for randomness in model outputs.
Shading indicates pointwise $95\%$ Wilson confidence intervals.
Same-model false-positive-rate results are reported in
\namedref{Appendix}{app:table1-cost-power-curves}.

\noindent\textbf{Cost and comparison criterion.}
Cost is the mean monetary expenditure per audit in USD, averaged over the
$R=25$ repetitions. It includes input- and output-token charges for both
endpoints, together with border discovery and calibration for B3IT.
We use monetary cost to account for differences in query length,
response length, and endpoint pricing. In each cost-power plot, the
horizontal axis shows mean audit cost on a logarithmic scale, and the
vertical axis shows empirical power. Higher power at a fixed cost, or
lower cost at a fixed power, indicates greater efficiency.

\noindent\textbf{Query construction.}
Our primary setting repeats the following instruction: ``\texttt{Choose a random lowercase English letter from a to z. Output exactly
that one letter and nothing else.}''
The alphabet is $\Acal_{26}=\{\mathsf{a},\ldots,\mathsf{z}\}$, and each
generation is capped at one output token.
We apply NFKC normalization, strip surrounding whitespace, and lowercase the
response. Any response outside the allowed alphabet is assigned to an
explicit \textsc{invalid} category. Each paired observation contains one
completion from each endpoint under the same query, so a budget of $n$
provides $n$ responses from each endpoint. We compare the empirical
categorical distributions using TV distance and calibrate the test with
$9{,}999$ within-pair permutations.

MET samples user messages from the \texttt{test\_sft} split of
\texttt{HuggingFaceH4/ultrachat\_200k}. Our method and MET use temperature
$1.0$ and top-$p$ $1.0$. We fix the provider route for each endpoint and
record realized token usage and charges. 
\revtext{We used OpenRouter to query the model APIs. \namedref{Appendix}{app:llm-api-sources} lists the provider endpoints.}

\subsection{Equality-Test Performance}\label{sec:met_perf}

\begin{figure}[!ht]
  \centering
  \vskip-0.15in
  \includegraphics[width=\textwidth,trim={0 4bp 0 12bp},clip]{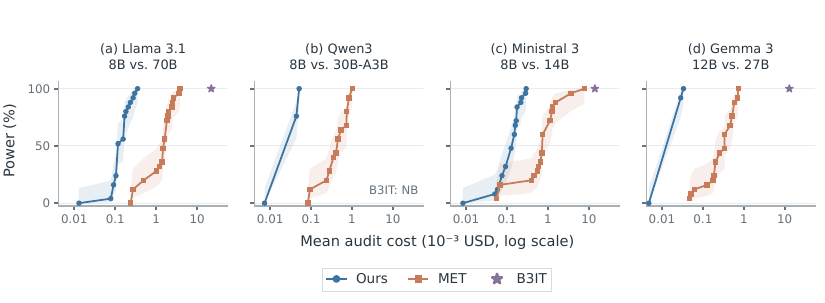}
  \caption{\textbf{cost-power comparison for four within-family model pairs}.
  Ours and MET show empirical Pareto frontiers, and B3IT shows its
  highest-power configuration. All methods use $R=25$ audits.
  Shading gives pointwise $95\%$ Wilson intervals, unadjusted for
  configuration selection. NB denotes no validated B3IT borders.}
  \label{fig:table1-within-family}
\end{figure}

\begin{figure}[!ht]
  \centering
  \vskip-0.45in
  \includegraphics[width=\textwidth,trim={0 4bp 0 12bp},clip]{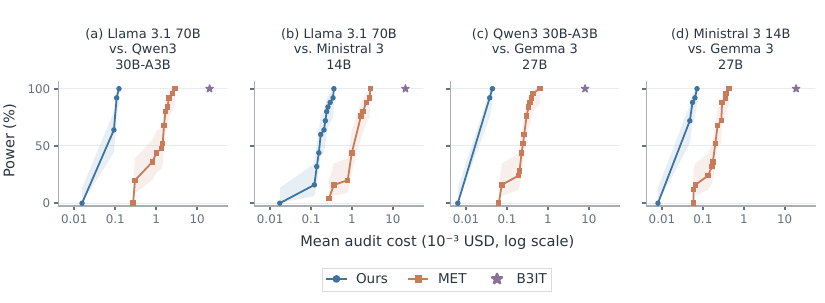}
  \caption{\textbf{cost-power comparison for four cross-family model pairs}.
  The evaluation and configuration-selection rules follow
  \cref{fig:table1-within-family}. Both figures use the same
  logarithmic cost scale.}
  \label{fig:table1-cross-family}
\end{figure}

We evaluate four within-family size changes and four cross-family
substitutions involving Llama 3.1, Qwen3, Ministral 3, and Gemma 3.
\cref{fig:table1-within-family,fig:table1-cross-family}
show the corresponding cost-power comparisons.
For our method, we evaluate query budgets
$n\in\{1,\ldots,100,150,200,300\}$ per endpoint.
MET varies the number of prompts over $m\in\{5,10,25\}$, the output-token
cap over $L\in\{5,10,25,50\}$, and the sample budget.
Each MET response independently samples a prompt uniformly with replacement.
We apply Hamming MMD to Unicode-codepoint sequences using $999$ global
row permutations. B3IT varies the number of border inputs and detection
samples per input. Responses are reused across nested query budgets.

For Ours and MET, we plot the empirical cost-power Pareto frontiers over
the evaluated parameter grid. We retain configurations for which no
evaluated setting has lower cost and at least as much power, or higher
power at no greater cost. For B3IT, we show the configuration with the
highest empirical power, breaking ties by cost.

\cref{fig:table1-within-family,fig:table1-cross-family}
show that our method reaches high empirical power at lower observed cost
across the evaluated model pairs. Compared with MET, our curves reach the
same high-power region with substantially less expenditure. The reported
B3IT configurations also incur higher total cost when border discovery
and calibration are included. The advantage holds for both within-family
size changes and cross-family substitutions, suggesting that the
one-character response retains useful model-specific differences across
these settings. These results support short categorical responses as a
cost-efficient choice for repeated model auditing.

\subsection{Ablation Study}

We use three representative model pairs for all ablations:
Llama-3.1-70B-Instruct paired with Llama-3.1-8B-Instruct,
Qwen3-30B-A3B-Instruct, or Hermes-3-Llama-3.1-70B.
These cover a size change, a cross-family substitution, and a fine-tuned
derivative. The panels follow this order in every ablation figure.
All ablations use the same TV statistic, $9{,}999$ paired permutations,
nominal significance level $\alpha=0.05$, and $R=25$ audits per configuration.
Each curve shows all evaluated query budgets, with cost and pointwise
confidence intervals computed as in the main comparison.
\revtext{\namedref{Appendix}{app:additional-ablations} reports additional studies on response length, invalid characters, the choice of test statistic, and the effects of quantization and fine-tuning.}

\noindent\textbf{Impact of the prompt.}
We compare the instruction alone with an UltraChat user message followed
by the same instruction. The latter condition uses messages from the
\texttt{test\_sft} split, with the same message sent to both endpoints.
Both conditions request one lowercase letter from $\Acal_{26}$ and use
the same response parser. This comparison examines if adding
language context improves efficiency.

\begin{figure}[!ht]
  \centering
  \includegraphics[width=0.8\textwidth,trim={0 2bp 0 2bp},clip]{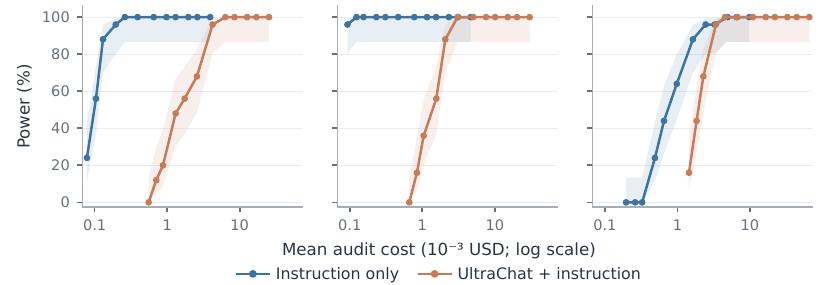}
  \caption{\textbf{Prompt ablation}. We compare the instruction alone with an
  UltraChat user message followed by the instruction. Panels show the
  size-change, cross-family, and fine-tuning comparisons from left to right.}
  \label{fig:ablation-prompt}
\end{figure}

\cref{fig:ablation-prompt} shows that the instruction alone reaches
high power at lower cost in all three comparisons. The advantage is
particularly clear for the size-change and cross-family pairs. Although
both prompt variants require more expenditure to distinguish the
fine-tuned derivative, the instruction-only query remains more efficient.
The additional UltraChat context increases input cost without improving
the observed cost-power trade-off, supporting a short, context-free
instruction as a practical default.

\noindent\textbf{Impact of alphabet choice.}
At $K=10$, we compare lowercase letters $\{\mathsf{a},\ldots,\mathsf{j}\}$,
uppercase letters $\{\mathsf{A},\ldots,\mathsf{J}\}$, and digits
$\{0,\ldots,9\}$. We fix the prompt structure, response length, and
statistical test, and disable case folding for the uppercase condition.
Holding the alphabet size fixed isolates the effect of symbol choice.

\begin{figure}[!ht]
  \centering
  \vskip-0.1in
  \includegraphics[width=0.8\textwidth,trim={0 2bp 0 2bp},clip]{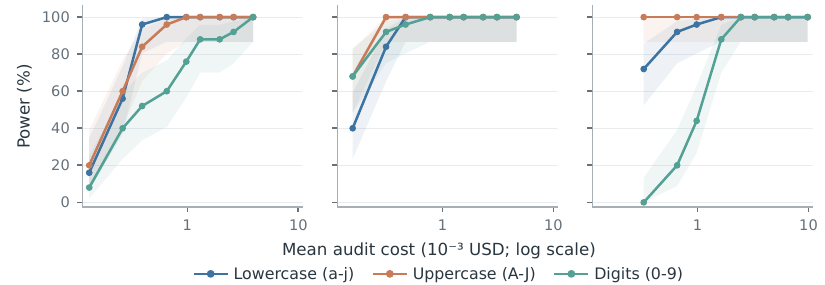}
  \caption{\textbf{Alphabet-choice ablation}. Each query requests one character from
  lowercase a--j, uppercase A--J, or digits 0--9, with $K=10$.}
  \label{fig:ablation-alphabet-choice}
\end{figure}

\cref{fig:ablation-alphabet-choice} shows that equal-sized alphabets
can produce different cost-power curves. Lowercase letters perform well
for the size-change comparison, while uppercase letters are particularly
effective for the fine-tuned derivative. Digits require more expenditure
to reach high power in these two comparisons. Thus, alphabet size alone
does not determine auditing efficiency. The choice of symbols also
influences how clearly the response distributions distinguish the models.

\noindent\textbf{Impact of alphabet size.} 
We vary $K\in\{2,4,8,16,26\}$ and request one of the first $K$
lowercase English letters. The prompt specifies the range beginning with
$\mathsf{a}$, and the parser uses the corresponding alphabet.
The response length remains one character, and the statistical test is
unchanged. \revtext{This comparison shows how the number of allowed symbols
affects the cost of distinguishing the models.}

\begin{figure}[!ht]
  \centering
  \includegraphics[width=\textwidth,trim={0 2bp 0 2bp},clip]{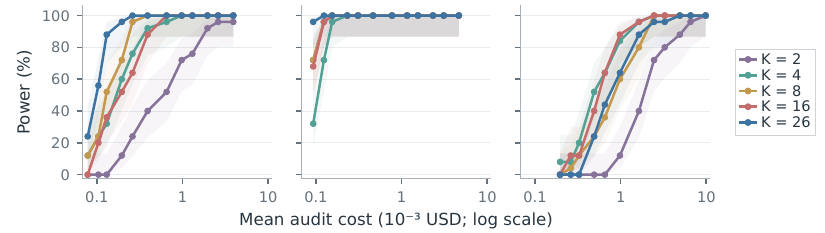}
  \caption{\revtext{\textbf{Alphabet-size ablation}.}
  Each query requests one lowercase letter from the specified alphabet.}
  \label{fig:ablation-alphabet-size}
\end{figure}

\cref{fig:ablation-alphabet-size} shows that the effect of alphabet
size varies across model pairs. The full alphabet performs well for the
size-change comparison, while intermediate sizes are competitive for the
fine-tuned derivative. Restricting the output to two letters requires
more expenditure to reach high power in both comparisons. The cross-family
pair is easier to distinguish across the evaluated alphabet sizes.
These results suggest that reducing the number of possible outcomes can
also weaken the model-specific differences retained by the query.
\section{Conclusion}

We study cost-efficient black-box model equality testing and propose a simple approach that requests one character from each model per response. Repeated responses form categorical distributions, which we compare using total variation distance and a paired permutation test. Experiments across same-family and cross-family model pairs demonstrate favorable cost-power trade-offs compared with existing methods. Ablation studies further show how prompt design, alphabet choice, and response length affect auditing efficiency. Our theoretical analysis establishes that, in a discrete attention model, a two-token query with single-symbol responses suffices to distinguish models with different response distributions. 



\newpage
\appendix

\textbf{\LARGE Appendix}

\section*{List of Contents}
In this appendix, we provide the following additional information:

\ifdefempty{\applist}{}{ %
  \begin{itemize}[leftmargin=0.05\linewidth]
    \applist
  \end{itemize}
}

\appsection{Missing Proofs}
\label{app:missing-proofs}

\subsection{Proof of \texorpdfstring{\cref{thm:attention_sample_complexity}}{the two-token query theorem}}
\label{app:theory_detailed_proofs}
\label{app:fmet}
\label{app:discrete_attention}

We prove \cref{thm:attention_sample_complexity} using the following
lemmas. For an event $A$, let $\mathbf1\{A\}$ be its indicator.
For an integer $n\geq0$ and $p\in[0,1]$, $\operatorname{Bin}(n,p)$
is the law of the sum of $n$ independent $\operatorname{Bern}(p)$ variables.

For $t\in\R$, let $\sigma(t):=(1+\exp(-t))^{-1}$.

\begin{lemma}[Response formula and equality]
\label{lem:plain_two_symbol_response}
Let $\Ab_0,\Ab_1\in\R^{K\times K}$ satisfy
\namedref{Definitions}{def:attention_response} and~\ref{def:attention_difference}.
For distinct $i,k\in[K]$ and $m\in\{0,1\}$, the query $q=(i,k)$ satisfies
\begin{align*}
  p_{\Ab_m}(i\mid q)&=\sigma(b_m(i,k)),\\
  p_{\Ab_m}(k\mid q)&=1-\sigma(b_m(i,k)),\\
  p_{\Ab_m}(j\mid q)&=0\qquad(j\notin\{i,k\}).
\end{align*}
Moreover, $\Delta=0$ if and only if
$\pb_{\Ab_0}(q)=\pb_{\Ab_1}(q)$ for every finite nonempty query $q$.
\end{lemma}

\begin{proof}
For $q=(i,k)$, the counts in \namedref{Definition}{def:attention_response} are
$c_i(q)=c_k(q)=1$ and $c_j(q)=0$ for $j\notin\{i,k\}$.
The last symbol is $k$.
Substituting these counts gives
\begin{align*}
  p_{\Ab_m}(i\mid q)
  &=\frac{\exp((A_m)_{ik})}{\exp((A_m)_{ik})+\exp((A_m)_{kk})}\\
  &=\frac1{1+\exp(-((A_m)_{ik}-(A_m)_{kk}))}\\
  &=\sigma(b_m(i,k)).
\end{align*}
The second equality divides the numerator and denominator by $\exp((A_m)_{ik})$.
The final equality uses the definitions of $b_m$ and $\sigma$.
Only $i$ and $k$ have positive counts, which proves the remaining response
formulas.

Suppose the response laws agree for every query.
Apply this hypothesis to every query $(i,k)$ with $i\neq k$.
The first formula gives $\sigma(b_0(i,k))=\sigma(b_1(i,k))$.
The function $\sigma$ is strictly increasing, so $b_0(i,k)=b_1(i,k)$ for
all distinct $i,k$.
Thus $\Delta=0$.

Conversely, suppose $\Delta=0$.
Fix a finite nonempty query $q$ ending in $k$, and define
$\lambda_k:=(A_1)_{kk}-(A_0)_{kk}$.
For $j\neq k$, equality of $b_0(j,k)$ and $b_1(j,k)$ gives
$(A_1)_{jk}=(A_0)_{jk}+\lambda_k$.
The same identity holds for $j=k$ by the definition of $\lambda_k$.
Hence, for every $i\in[K]$,
\begin{align*}
  p_{\Ab_1}(i\mid q)
  &=\frac{c_i(q)\exp((A_0)_{ik}+\lambda_k)}
    {\sum_{j=1}^Kc_j(q)\exp((A_0)_{jk}+\lambda_k)}\\
  &=\frac{c_i(q)\exp((A_0)_{ik})}
    {\sum_{j=1}^Kc_j(q)\exp((A_0)_{jk})}\\
  &=p_{\Ab_0}(i\mid q).
\end{align*}
The second equality cancels the positive factor $\exp(\lambda_k)$.
The denominator is positive because the query is nonempty.
This proves the converse.
\end{proof}

For the following lemmas, use the binary observations in
\namedref{Definition}{def:binary_permutation}.
We write them explicitly to fix the notation.
For an integer $n\geq1$, let the variables
$X_{m,j}\sim\operatorname{Bern}(p_m)$, $m\in\{0,1\}$ and $j\in[n]$,
be mutually independent.
Define
\begin{align*}
  Z_j&:=X_{0,j}-X_{1,j},
  &S&:=\sum_{j=1}^n Z_j,
  &M&:=\sum_{j=1}^n|Z_j|,\\
  g&:=|p_0-p_1|,
  &r&:=p_0(1-p_1)+p_1(1-p_0).
\end{align*}
Thus $M$ is the number of pairs whose responses differ, and $r$ is the
probability that the responses in one pair differ.
The empirical total variation statistic is $|S|/n$.
For independent uniform signs $\xi_j\in\{-1,1\}$, its exact paired
permutation $p$-value is
\begin{align*}
  \pi:=\Pr_{\xi}\left[
    \left|\sum_{j=1}^n\xi_jZ_j\right|\geq|S|
    \,\middle|\,Z_1,\ldots,Z_n\right].
\end{align*}
When $M=0$, this definition gives $\pi=1$.

\begin{lemma}[Distribution of the pairs whose responses differ]
\label{lem:plain_different_pairs}
The count $M$ has distribution $\operatorname{Bin}(n,r)$.
If $r>0$, conditional on $M=m$, the $m$ nonzero values of $Z_j$ are
independent signs, each with probability $p_0(1-p_1)/r$ of being positive.
Conditional on any observed data with $M\geq1$, the permutation $p$-value
satisfies
\begin{align*}
  \pi\leq2\exp\left(-\frac{S^2}{2M}\right).
\end{align*}
\end{lemma}

\begin{proof}
Independence of the two responses in one pair gives
\begin{align*}
  \Pr[Z_j=1]&=p_0(1-p_1),\\
  \Pr[Z_j=-1]&=p_1(1-p_0),\\
  \Pr[|Z_j|=1]&=r.
\end{align*}
Independence across pairs proves the binomial law of $M$.
Conditional on any specified set of nonzero indices, the corresponding
signs remain independent, each positive with probability $p_0(1-p_1)/r$.
This product distribution depends on the number of selected indices but not
their identities.
Conditioning only on $M=m$ therefore gives the same distribution for the
nonzero signs in index order.

Next condition on the observed values of $Z_1,\ldots,Z_n$.
Multiplying each nonzero $Z_j$ by an independent uniform sign produces an
independent uniform sign.
The zero values remain zero.
Thus $\sum_j\xi_jZ_j$ has the same distribution as the sum of $M$
independent uniform signs.
Hoeffding's two-sided inequality at threshold $|S|$ gives the stated bound.
\end{proof}

\begin{lemma}[Type-I error of the exact test]
\label{lem:plain_binary_level}
For every $p_0=p_1\in[0,1]$ and $\alpha\in(0,1)$,
\begin{align*}
  \Pr[\pi\leq\alpha]\leq\alpha.
\end{align*}
\end{lemma}

\begin{proof}
Condition on the unordered responses in each pair.
When the two responses differ, their two possible orders have equal
probability under $p_0=p_1$.
These orders are independent across pairs conditional on the unordered
responses.
Consequently, the conditional distribution of the observed statistic agrees
with its permutation distribution.

To account for ties, let $V$ be any random variable with finitely many real
values and let $V'$ be an independent copy.
For a possible value $v$, define $a(v):=\Pr[V'\geq v]$.
The possible values satisfying $a(v)\leq\alpha$ form an upper tail whose
total probability is at most $\alpha$.
Therefore $\Pr[a(V)\leq\alpha]\leq\alpha$.
Apply this fact to the conditional distribution of $|S|/n$.
When $M=0$, the statistic is zero and $\pi=1$, so the same conclusion holds.
Averaging over the unordered responses proves the claim.
\end{proof}

\begin{lemma}[Error bounds for the exact test]
\label{lem:plain_binary_power}
\label{lemma:binary_exact_power}
For $\alpha\in(0,1)$, the exact test has type-I error at most $\alpha$
under every $p_0=p_1$.
Now let $p_0\neq p_1$ and let $\alpha,\beta\in(0,1)$.
If
\begin{align*}
  n\geq\frac{16r}{g^2}
    \log\frac2{\min\{\alpha,\beta\}},
\end{align*}
then $\Pr[\pi\leq\alpha]\geq1-\beta$.
\end{lemma}

\begin{proof}
The type-I error statement is \namedref{Lemma}{lem:plain_binary_level}.
We prove the power statement.
Exchanging the endpoint names changes the sign of $S$ but not the test.
We may therefore assume $p_0>p_1$.
Since $g>0$, also $r>0$.
Define $\theta:=g/r$.
The probabilities of $Z_j=1$ and $Z_j=-1$ sum to $r$ and differ by $g$.
Thus $0<\theta\leq1$.
By \namedref{Lemma}{lem:plain_different_pairs},
\begin{align*}
  \mathbb E[S\mid M=m]=m\theta.
\end{align*}
Define
\begin{align*}
  \Ecal:=\{M\geq nr/2\}\cap\{S\geq M\theta/2\}.
\end{align*}
The lower-tail Chernoff bound for $M\sim\operatorname{Bin}(n,r)$ gives
\begin{align*}
  \Pr[M<nr/2]\leq \exp(-nr/8).
\end{align*}
For every integer $m\geq nr/2$, Hoeffding's inequality conditional on $M=m$
gives
\begin{align*}
  \Pr[S<m\theta/2\mid M=m]
  &\leq \exp(-m\theta^2/8)\\
  &\leq\exp\left(-\frac{ng^2}{16r}\right).
\end{align*}
The second inequality uses $m\geq nr/2$ and $\theta=g/r$.
Since $g\leq r$, a union bound gives
\begin{align*}
  \Pr[\Ecal^{\mathsf c}]
  &\leq \exp(-nr/8)+\exp\left(-\frac{ng^2}{16r}\right)\\
  &\leq2\exp\left(-\frac{ng^2}{16r}\right)\\
  &\leq\beta.
\end{align*}
The last inequality follows from the assumed sample size.

On $\Ecal$, $M\geq nr/2>0$.
\namedref{Lemma}{lem:plain_different_pairs} gives
\begin{align*}
  \pi
  &\leq2\exp\left(-\frac{S^2}{2M}\right)\\
  &\leq2\exp(-M\theta^2/8)\\
  &\leq2\exp\left(-\frac{ng^2}{16r}\right)\\
  &\leq\alpha.
\end{align*}
The second inequality uses $S\geq M\theta/2$.
The third uses $M\geq nr/2$.
Thus the test rejects on an event of probability at least $1-\beta$.
\end{proof}

\begin{lemma}[A bound for two logistic probabilities]
\label{lem:plain_logistic_ratio}
Let $B\geq0$ and let $x,y\in[-B,B]$ with $x\neq y$.
Define $\delta:=|x-y|$, $p_0:=\sigma(x)$, $p_1:=\sigma(y)$,
$g:=|p_0-p_1|$, and $r:=p_0(1-p_1)+p_1(1-p_0)$.
Then
\begin{align*}
  \frac{r}{g^2}\leq\frac{16\exp(B)}{\delta^2}.
\end{align*}
\end{lemma}

\begin{proof}
Define $a:=(x+y)/2$ and $h:=|x-y|/2$.
Then $h>0$ and $|a|+h=\max\{|x|,|y|\}\leq B$.
For $t\in\R$, define
$\cosh(t):=(\exp(t)+\exp(-t))/2$ and $\sinh(t):=(\exp(t)-\exp(-t))/2$.
Substituting $p_0$ and $p_1$ gives
\begin{align*}
  g
  &=\frac{|\exp(x)-\exp(y)|}{(1+\exp(x))(1+\exp(y))}
    =\frac{\sinh(h)}{\cosh(a)+\cosh(h)},\\
  r
  &=\frac{\exp(x)+\exp(y)}{(1+\exp(x))(1+\exp(y))}
    =\frac{\cosh(h)}{\cosh(a)+\cosh(h)}.
\end{align*}
For each second equality, divide the numerator and denominator by $2\exp(a)$.

For nonnegative $u,v$, the addition formula for $\cosh$ gives
\begin{align*}
  \cosh(u+v)+1-\cosh(u)-\cosh(v)
  =(\cosh(u)-1)(\cosh(v)-1)+\sinh(u)\sinh(v)\geq0.
\end{align*}
Taking $u=|a|$ and $v=h$ gives
\begin{align*}
  \cosh(a)+\cosh(h)\leq1+\cosh(B).
\end{align*}
This uses $|a|+h\leq B$ and monotonicity of $\cosh$ on $[0,\infty)$.
Since $\delta=2h$, we obtain
\begin{align*}
  \frac{\delta^2 r}{(2+2\cosh(B))g^2}
  &=\frac{2h^2\cosh(h)(\cosh(a)+\cosh(h))}
    {(1+\cosh(B))\sinh^2(h)}\\
  &\leq\frac{2h^2\cosh(h)}{\sinh^2(h)}\\
  &\leq\frac{4(\cosh(h)-1)\cosh(h)}{\sinh^2(h)}\\
  &=\frac{4\cosh(h)}{\cosh(h)+1}\\
  &\leq4.
\end{align*}
The second inequality uses $h^2\leq2(\cosh(h)-1)$, which follows from the
power series for $\cosh$.
The following equality uses
$\sinh^2(h)=(\cosh(h)-1)(\cosh(h)+1)$.
Since $2+2\cosh(B)=2+\exp(B)+\exp(-B)\leq4\exp(B)$ for $B\geq0$, the claimed bound follows.
\end{proof}

\begin{theorem}[Restatement of \cref{thm:attention_sample_complexity}]
\label{thm:attention_sample_complexity_append}
Consider two discrete attention models as in
\namedref{Definition}{def:attention_response}, and suppose their model
difference $\Delta$ in \namedref{Definition}{def:attention_difference}
is positive. There exists a query $q_\star\in[K]^2$ with the following
properties.
\begin{enumerate}[label=\textbf{\arabic*.}, leftmargin=*, nosep, topsep=2pt]
  \item \textbf{Existence.} The two endpoints have different response distributions at $q_\star$:
  $\pb_{\Ab_0}(q_\star)\ne\pb_{\Ab_1}(q_\star)$.

  \item \textbf{Sample complexity.} Suppose in addition that $B\leq B_0$ for a fixed constant $B_0$.
  Given $q_\star$, the paired TV permutation test in
  \namedref{Definition}{def:binary_permutation}, run at level
  $0<\eta\leq1/3$, has power at least $1-\eta$ using
  $O(\Delta^{-2}\log(1/\eta))$ samples from each endpoint.
  Its type-I error under the equality null is at most $\eta$.
\end{enumerate}
\end{theorem}

\begin{proof}
\textbf{Part 1 (Existence).}
Since $K$ is finite and $\Delta>0$, choose distinct $i_\star,k_\star\in[K]$
that attain the maximum defining $\Delta$.
Let $q_\star:=(i_\star,k_\star)$.
By \namedref{Lemma}{lem:plain_two_symbol_response}, both response distributions
are supported on $\{i_\star,k_\star\}$.
Encode response $i_\star$ as one and response $k_\star$ as zero.
The two Bernoulli parameters are
\begin{align*}
  p_0:=\sigma(b_0(i_\star,k_\star)),
  \qquad
  p_1:=\sigma(b_1(i_\star,k_\star)).
\end{align*}
The two arguments differ by $\Delta>0$ in absolute value. Since $\sigma$
is strictly increasing, $p_0\ne p_1$, so the response distributions differ at $q_\star$.

\noindent\textbf{Part 2 (Sample complexity).}
Fix the same $q_\star$ and suppose $B\leq B_0$. Both arguments lie in
$[-B,B]$, so \namedref{Lemma}{lem:plain_logistic_ratio} gives
\begin{align*}
  \frac r{g^2}\leq\frac{16\exp(B)}{\Delta^2}.
\end{align*}
Applying \namedref{Lemma}{lem:plain_binary_power} with $\alpha=\beta=\eta$ shows that
\begin{align*}
  n=\left\lceil\frac{256\exp(B)}{\Delta^2}
                    \log\frac2\eta\right\rceil
\end{align*}
samples per endpoint suffice for type-II error at most $\eta$.
\namedref{Lemma}{lem:plain_binary_level} gives type-I error at most $\eta$ for
every equal pair of binary response laws at this query.
The test compares the exact permutation $p$-value with $\eta$ and does not
use $g$, $r$, $B$, or $\Delta$ in its rejection rule.
These quantities only enter the sufficient sample-size bound.
Since $r/g^2\geq1$, the ratio bound above implies
$\exp(B)/\Delta^2\geq1/16$.
Thus the ceiling does not change the order of the bound. Since $B\leq B_0$
and $0<\eta\leq1/3$, we obtain $n=O(\Delta^{-2}\log(1/\eta))$, with a
hidden constant depending only on $B_0$.
There are $2n$ calls, each consuming two input tokens and returning one
output token, for totals of $4n$ input tokens and $2n$ output tokens.
\end{proof}

\begin{revisionblock}
\subsection{Proof of \texorpdfstring{\namedref{Proposition}{thm:fixed-channel-main}}{the fixed-query proposition}}
\label{app:fixed-channel-supplement}

We prove \namedref{Proposition}{thm:fixed-channel-main} through three lemmas.
Throughout, fix the query, deterministic parser, and endpoint/decoder
configurations before sampling. Let $P_q$ and $Q_q$ be the parsed response laws of the API and reference model, respectively, on $\wt{\Acal}$. Set $d:=|\wt{\Acal}|$ and write
$\delta_q=\TV(P_q,Q_q)$.
The samples $X_1,\ldots,X_n\sim P_q$ and
$Y_1,\ldots,Y_n\sim Q_q$ are iid within each endpoint and all $2n$
responses are mutually independent. Set
\begin{align*}
 v_i=\eb_{X_i}-\eb_{Y_i},\qquad
 T_0:=T_{\mathrm{obs}}=\frac1{2n}\Big\|\sum_i v_i\Big\|_1,\qquad
 T_b=\frac1{2n}\Big\|\sum_i\xi_{bi}v_i\Big\|_1.
\end{align*}
Here $\eb_z$ is the category-$z$ basis vector, and all
$\xi_{bi}\in\{-1,1\}$ are independent uniform signs independent of the
responses. Write $\xi_b=(\xi_{bi})_{i=1}^n$ for the $b$-th mask. Thus the $J$ masks are sampled from the full pair-swap group
with replacement, including the identity. We use
\begin{align*}
 \wh{p}=\frac{1+\sum_{b=1}^J\mathbf1\{T_b\ge T_0\}}{J+1},
 \qquad k_\alpha=\lfloor\alpha(J+1)\rfloor,
\end{align*}
with $n,J\ge1$, $0<\alpha<1$, and rejection at $\wh{p}\le\alpha$.
For one independent mask $\xi$, write $T_\xi$ for its statistic.

\begin{lemma}[Finite Monte Carlo level]
\label{lem:fixed-channel-mc-level}
If $P_q=Q_q$, then
$\Pr[\wh{p}\le\alpha]\le k_\alpha/(J+1)\le\alpha$.
\end{lemma}
\begin{proof}
Condition on the unordered observations in every pair. A distinct pair
has a fair orientation, independently across pairs. For equal pairs,
introduce independent latent fair signs without changing the data.
Let $\varepsilon\in\{-1,1\}^n$ collect these orientations.
The observed and randomized orientations are
$\varepsilon,\xi_1\varepsilon,\ldots,\xi_J\varepsilon$, with coordinatewise
products. These vectors are mutually independent and uniform because their
values uniquely determine $\varepsilon$ and every independent mask.
Consequently, $T_0,\ldots,T_J$ are conditionally exchangeable.

For any $J+1$ real values, at most $k_\alpha$ indices have tie-inclusive upper
rank at most $k_\alpha$. Since $1+\sum_{b=1}^J\mathbf1\{T_b\ge T_0\}$ is the
upper rank of $T_0$, exchangeability bounds the conditional rejection
probability by $k_\alpha/(J+1)$. Averaging proves the claim. Equal pairs and
statistic ties require no exclusion.
\end{proof}

\begin{lemma}[Observed separation]
\label{lem:fixed-channel-observed-separation}
If $\delta_q>0$, then
$\Pr[T_0<\delta_q/2]\le \exp(-n\delta_q^2/8)$.
\end{lemma}
\begin{proof}
The subset characterization of TV gives a fixed
$S_*\subseteq\wt{\Acal}$ with $P_q(S_*)-Q_q(S_*)=\delta_q$.
The independent variables
$W_i=\mathbf1\{X_i\in S_*\}-\mathbf1\{Y_i\in S_*\}$ lie in $[-1,1]$
and have mean $\delta_q$. Moreover, $T_0\ge n^{-1}\sum_i W_i$.
Hoeffding's inequality therefore gives
\begin{align*}
 \Pr[T_0<\delta_q/2]
 \le\Pr\!\left[n^{-1}\sum_i W_i-\delta_q<-\delta_q/2\right]
 \le\exp\!\left(-\frac{2n(\delta_q/2)^2}{2^2}\right)
 =\exp(-n\delta_q^2/8).
\end{align*}
\end{proof}

\begin{lemma}[Conditional permutation tail]
\label{lem:fixed-channel-swap-tail}
For every observed sample and every $t>0$,
$\Pr_\xi[T_\xi\ge t\mid X,Y]\le2^d \exp(-nt^2/2)$.
\end{lemma}
\begin{proof}
For $S\subseteq\wt{\Acal}$, set
$z_i(S)=\mathbf1\{X_i\in S\}-\mathbf1\{Y_i\in S\}$.
Conditional on the data, $\xi_i z_i(S)$ are independent, centered, and
in $[-1,1]$. By Hoeffding's inequality, the probability that their average is at
least $t$ is at most $\exp(-2nt^2/2^2)=\exp(-nt^2/2)$.
For every mask the signed category differences sum to zero, so
\begin{align*}
 T_\xi=\max_{S\subseteq\wt{\Acal}}\frac1n\sum_i\xi_i z_i(S).
\end{align*}
Taking a union bound over the $2^d$ subsets proves the claim.
\end{proof}

\begin{proposition}[Restatement of \namedref{Proposition}{thm:fixed-channel-main}]
\label{thm:fixed-channel-main_append}
Draw $n\geq1$ independent responses from each endpoint, independently
across endpoints. Apply the paired TV permutation test in
\cref{sec:one_character_method} with $J\geq1$ independent uniform swap
masks drawn with replacement, independently of the responses.
For $0<\alpha<1$, let $k_\alpha:=\lfloor\alpha(J+1)\rfloor$.
Then the Monte Carlo $p$-value $\wh{p}$ satisfies:
\begin{enumerate}[label=\textbf{\arabic*.}, leftmargin=*, nosep, topsep=2pt]
  \item \textbf{Type-I error.} If $P_q=Q_q$, then
  $\Pr[\wh{p}\leq\alpha]\leq k_\alpha/(J+1)\leq\alpha$.

  \item \textbf{Power.} If $P_q\ne Q_q$ and $k_\alpha\geq1$, then
  \begin{align*}
    \Pr[\wh{p}\leq\alpha]
    \geq 1-\min\!\left\{1,
    \left(1+\frac{2^dJ}{k_\alpha}\right)
    \exp(-n\delta_q^2/8)\right\}.
  \end{align*}
\end{enumerate}
\end{proposition}

\begin{proof}
\textbf{Part 1 (Type-I error).}
Under $P_q=Q_q$, \namedref{Lemma}{lem:fixed-channel-mc-level} gives
$\Pr[\wh{p}\leq\alpha]\leq k_\alpha/(J+1)\leq\alpha$.
If $k_\alpha=0$, the minimum possible value $1/(J+1)$ of $\wh{p}$ exceeds
$\alpha$, so the test never rejects.

\noindent\textbf{Part 2 (Power).}
Suppose $P_q\ne Q_q$ and $k_\alpha\ge1$. Then $\delta_q>0$. Let
$E=\{T_0\ge\delta_q/2\}$.
\namedref{Lemma}{lem:fixed-channel-observed-separation} gives
$\Pr[E^c]\le \exp(-n\delta_q^2/8)$.
On $E$, \namedref{Lemma}{lem:fixed-channel-swap-tail} bounds the exact conditional
tail $\pi=\Pr_\xi[T_\xi\ge T_0\mid X,Y]$ by
$2^d \exp(-n\delta_q^2/8)$.
Conditional on the data,
$C=\sum_{b=1}^J\mathbf1\{T_b\ge T_0\}\sim\operatorname{Bin}(J,\pi)$,
and $\wh{p}>\alpha$ is equivalent to $C\ge k_\alpha$.
Markov's inequality and the preceding bounds imply
\begin{align*}
 \Pr[\wh{p}>\alpha]
 &\le\Pr[E^c]+\mathbb E\!\left[\mathbf1_E\frac{J\pi}{k_\alpha}\right]\\
 &\le\left(1+\frac{2^dJ}{k_\alpha}\right)\exp(-n\delta_q^2/8).
\end{align*}
Since this probability is also at most one, taking complements gives
\begin{align*}
  \Pr[\wh{p}\leq\alpha]
  \geq 1-\min\!\left\{1,\left(1+\frac{2^dJ}{k_\alpha}\right)
  \exp(-n\delta_q^2/8)\right\}.
\end{align*}
For $0<\beta<1$, power at least $1-\beta$ follows whenever
\begin{align*}
 n\ge\left\lceil\frac8{\delta_q^2}
          \log\left(\frac{1+2^dJ/k_\alpha}{\beta}\right)\right\rceil.
\end{align*}
If $\alpha(J+1)\ge2$, then $k_\alpha\ge\alpha(J+1)/2$ and $J/k_\alpha\le2/\alpha$,
which gives the sufficient order
$O((d+\log(1/(\alpha\beta)))/\delta_q^2)$.
The audit uses $2n$ endpoint responses. All swaps reuse those responses.
\end{proof}


\end{revisionblock}
\appsection{Same-Model False-Positive Rates}
\label{app:table1-cost-power-curves}

Following MET~\citep{gao2025model}, we evaluate false positives using
same-model comparisons. The false-positive rate (FPR) is the fraction of
audits that reject equality when both samples come from the same model.
Each comparison of models $A$ and $B$ includes $A$--$A$ and $B$--$B$
controls, each evaluated over $R=25$ repetitions. These controls check
whether a method also reports differences on unchanged models.

\cref{tab:table1-fpr-summary} summarizes the same-model controls for
the eight model pairs in \cref{fig:table1-within-family,fig:table1-cross-family}.
Ours and MET use the cheapest plotted configuration reaching $80\%$
empirical power. B3IT uses its plotted highest-power configuration,
breaking ties by cost and then $k$, $d$, and $M$.
The main-text curves and this summary use power and cost for configuration
selection, without screening on empirical FPR. Elevated FPR values are
retained in the table.

\begin{table}[!ht]
\centering
\caption{Same-model empirical FPR for the eight model pairs in \cref{fig:table1-within-family,fig:table1-cross-family} at the selected configurations. For each pair A versus B, we report the larger of the A--A and B--B rates, each estimated over $R=25$ audits. NB denotes no validated B3IT borders.}
\label{tab:table1-fpr-summary}
\small
\resizebox{0.5\textwidth}{!}{%
\begin{tabular}{@{}lrrr@{}}
\toprule
Model pair & Ours & MET & B3IT \\
\midrule
Llama 3.1 8B vs. 70B & 0.04 & 0.16 & 0.00 \\
Qwen3 8B vs. 30B-A3B & 0.00 & 0.20 & NB \\
Ministral 3 8B vs. 14B & 0.04 & 0.08 & 0.00 \\
Gemma 3 12B vs. 27B & 0.00 & 0.04 & 0.76 \\
\midrule
Llama 3.1 70B vs. Qwen3 30B-A3B & 0.00 & 0.12 & 0.00 \\
Llama 3.1 70B vs. Ministral 3 14B & 0.04 & 0.12 & 0.04 \\
Qwen3 30B-A3B vs. Gemma 3 27B & 0.00 & 0.16 & 0.08 \\
Ministral 3 14B vs. Gemma 3 27B & 0.00 & 0.08 & 0.00 \\
\bottomrule
\end{tabular}%
}
\end{table}



\appsection{Sources of the LLM APIs}
\label{app:llm-api-sources}\label{app:review-evidence}
All API experiments are routed through OpenRouter using the fixed provider endpoints listed in \cref{tab:review-deployment-invalid}, with provider fallback disabled. Both our method and MET sample at $T=1$ and $\text{top-}p=1$, whereas B3IT uses raw completions with $T=0$, $\text{top-}p=1$, and a one-token cap. For Qwen3-8B, reasoning mode is explicitly disabled via \texttt{reasoning=\{effort:none\}}. Across all evaluated endpoints, models follow the one-character instruction reliably, with half exhibiting zero invalid outputs and the remaining models maintaining low invalid rates.

\begin{table}[!ht]
\centering\scriptsize\setlength{\tabcolsep}{3pt}
\begin{tabular}{@{}p{.45\linewidth}p{.25\linewidth}r@{}}
\toprule
\textbf{Requested model ID} & \textbf{Source} & \textbf{Invalid rate} \\
\midrule
\path{meta-llama/llama-3.1-8b-instruct} & DeepInfra / FP8 & 0.007\% \\
\path{meta-llama/llama-3.1-70b-instruct} & DeepInfra / FP8 & 2.793\% \\
\path{qwen/qwen3-8b} & Alibaba / unknown & 0.000\% \\
\path{qwen/qwen3-30b-a3b-instruct-2507} & Nebius / FP8 & 0.000\% \\
\path{mistralai/ministral-8b-2512} & Mistral / unknown & 0.073\% \\
\path{mistralai/ministral-14b-2512} & Mistral / unknown & 3.040\% \\
\path{google/gemma-3-12b-it} & DeepInfra / BF16 & 0.000\% \\
\path{google/gemma-3-27b-it} & Nebius / FP8 & 0.000\% \\
\bottomrule
\end{tabular}
\caption{Hosted model endpoints and per-model invalid response rates across the main API experiments, computed over $15{,}000$ responses per model.}
\label{tab:review-deployment-invalid}
\end{table}

\appsection{Additional Ablation Studies}
\label{app:additional-ablations}

For the response-length ablation, we use three representative model pairs:
Llama-3.1-70B-Instruct paired with Llama-3.1-8B-Instruct,
Qwen3-30B-A3B-Instruct, or Hermes-3-Llama-3.1-70B.
These cover a size change, a cross-family substitution, and a fine-tuned
derivative. The panels in \cref{fig:ablation-response-length} follow this order.
We use the same TV statistic, $9{,}999$ paired permutations,
nominal significance level $\alpha=0.05$, and $R=25$ audits per configuration
as in the main experiments. Each curve shows all evaluated query budgets
and the corresponding pointwise confidence intervals.




\subsection{Impact of Response Length}
We fix the alphabet to the 26 lowercase letters and request a random string
of $L\in\{1,\ldots,10\}$ letters, with the output-token cap set to $L$.
After normalization, whitespace stripping, and lowercasing, a valid response
must contain exactly $L$ allowed letters. Each complete valid string is
treated as one categorical outcome, and all other responses map to
\textsc{invalid}. Cost is computed from realized token usage. Thus, the
comparison evaluates each complete response as the fingerprint at the
requested length.

\begin{figure}[!ht]
  \centering
  \includegraphics[width=\textwidth,trim={0 2bp 0 2bp},clip]{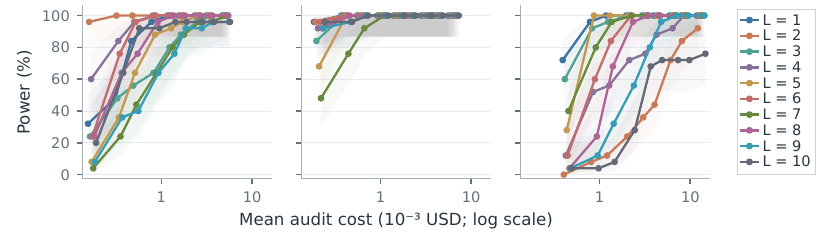}
  \caption{Response-length ablation. Queries request $L=1,\ldots,10$
  lowercase letters, with an output-token cap of $L$.}
  \label{fig:ablation-response-length}
\end{figure}

\cref{fig:ablation-response-length} shows no consistent improvement
as the requested response length increases. A single character is
competitive for the size-change and cross-family comparisons. Longer
responses can improve efficiency for the fine-tuned derivative, but the
benefit depends on the chosen length. This variation suggests that extra
characters are useful when the additional response information offsets
their generation cost. The results support one character as a simple,
low-cost default, while leaving room for pair-specific benefits from
longer responses.

\begin{revisionblock}
\subsection{Impact of Invalid Characters}
To verify that detection is not driven by formatting artifacts, \cref{fig:review-format} decomposes the signal across all eight pairs from \cref{sec:met_perf} into three variants: our full 27-category test, a valid-only variant restricted to pairs of valid letters, and a validity-only baseline. Across every model pair, the valid-only variant reliably achieves full detection power, confirming that genuine differences in the letter distributions drive the test. For instance, on pairs with zero invalid responses such as Qwen3 and Gemma 3, the validity-only baseline remains at zero power while the full and valid-only tests coincide and rapidly reach full detection. Meanwhile, retaining the explicit invalid category consistently matches or improves upon valid-only filtering by capturing subtle differences in instruction compliance without discarding samples.

\begin{figure}[!ht]
\centering
\includegraphics[width=\textwidth]{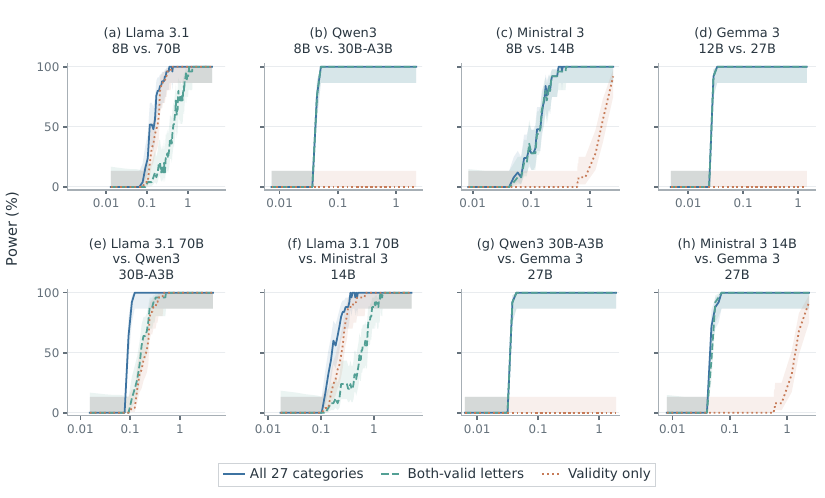}
\par{\sffamily\fontsize{7}{8}\selectfont Mean audit cost ($10^{-3}$ USD, log scale)\par}
\caption{Output-format ablation across the eight model pairs, comparing the full 27-category test, both-valid-letter filtering, and a validity-only baseline on the same responses. Shading indicates pointwise $95\%$ Wilson intervals.}
\label{fig:review-format}
\end{figure}

\subsection{Impact of Test Statistics}
\cref{fig:review-statistics} compares permutation-calibrated total variation (TV), Pearson's $\chi^2$, and $G$-statistics on identical one-token responses. All three statistics follow closely aligned cost-power trajectories and rapidly attain full detection power with well-controlled false-positive rates. Specifically, on Llama 3.1 8B vs.\ 70B the three curves nearly overlap, while on the more challenging fine-tuned pair (Llama 3.1 70B vs.\ Hermes 3 70B) Pearson and $G$ yield modest intermediate gains before all three converge to full power. These results confirm that the strong cost efficiency of our approach stems from the one-character categorical channel itself rather than sensitivity to a specific statistic, supporting TV as a simple and theoretically grounded default.

\begin{figure}[!ht]
\centering
\includegraphics[width=0.8\textwidth]{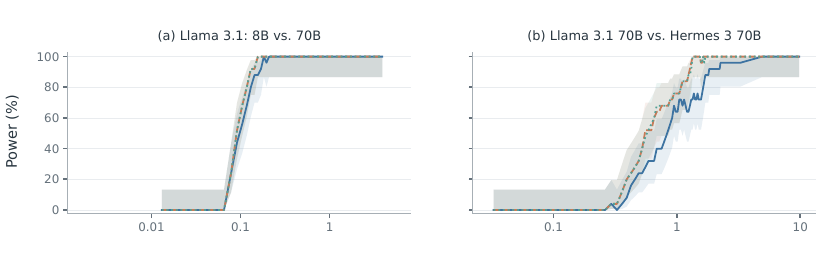}
\par{\sffamily\fontsize{7}{8}\selectfont Mean audit cost ($10^{-3}$ USD, log scale)\par}
\smallskip
{\sffamily\fontsize{6.5}{8}\selectfont
\definecolor{tvblue}{HTML}{3D73A1}\definecolor{pearsonrust}{HTML}{C77B58}\definecolor{gteal}{HTML}{53A095}%
\setlength{\fboxrule}{0.5pt}\setlength{\fboxsep}{2.3pt}%
\fcolorbox[HTML]{CFD3D7}{FFFFFF}{%
\tikz[baseline=-.45ex]\draw[tvblue,line width=.85pt] (0,0)--(12pt,0);\,TV\quad
\tikz[baseline=-.45ex]\draw[pearsonrust,dashed,line width=.85pt] (0,0)--(12pt,0);\,Pearson\quad
\tikz[baseline=-.45ex]\draw[gteal,dotted,line width=.85pt] (0,0)--(12pt,0);\,G}}
\caption{Comparison of TV, Pearson, and $G$ test statistics on identical one-token responses using $9{,}999$ paired permutations. Shading indicates pointwise $95\%$ Wilson intervals.}
\label{fig:review-statistics}
\end{figure}

\subsection{Impact of Quantization and Fine-tuning}
To evaluate sensitivity to fine-grained model modifications under controlled local conditions, we compare Qwen2-1.5B-Instruct (BF16) against NF4 and INT8 quantization as well as a lightweight rank-8 LoRA fine-tune (SFT500). We evaluate our method at $T\in\{1, 0.5\}$ alongside MET ($T=0.5$) and RUT~\citep{zhu2026auditing} under a unified per-token cost tariff, considering both cold-start auditing and amortization of RUT's reference bank over $H=100$ audits. Notably, B3IT fails to discover any validated border input on the BF16 reference model within its search budget.

As shown in \cref{fig:review-controlled} and \cref{tab:review-controlled}, our method delivers substantially better cost-power trade-offs than existing baselines on these closely related variants. For both NF4 quantization and LoRA fine-tuning, our approach---particularly at $T=0.5$---rapidly reaches full detection power while maintaining well-controlled same-model false-positive rates. For instance, on SFT500 our method achieves complete detection at low cost without requiring a pre-built reference bank or teacher-forcing access, whereas MET remains ineffective and RUT plateaus at considerably lower power even after reference-bank amortization. Detecting near-lossless INT8 quantization remains challenging for all black-box tests at small budgets, yet lowering the temperature still enables our method to outperform the baselines.

\begin{table}[!ht]
\centering\footnotesize\setlength{\tabcolsep}{4pt}
\begin{tabular}{llrrr}
\toprule
\textbf{Comparison / method} & \textbf{Setting / budget} & \textbf{AB} & \textbf{Parent self} & \textbf{Target self} \\
\midrule
NF4 / Ours & $T=1,n=128$ & 16/25 & 0/25 & 3/25 \\
INT8 / Ours & $T=1,n=300$ & 0/25 & 0/25 & 0/25 \\
SFT500 / Ours & $T=1,n=128$ & 5/25 & 0/25 & 0/25 \\
SFT500 / Ours & $T=0.5,n=16$ & 2/25 & 1/25 & 0/25 \\
SFT500 / Ours & $T=0.5,n=128$ & 20/25 & 0/25 & 0/25 \\
SFT500 / Ours & $T=0.5,n=300$ & 25/25 & 1/25 & 4/25 \\
SFT500 / MET & $N=32$ & 3/25 & 0/25 & 2/25 \\
SFT500 / RUT & $P=16,M=100$ & 12/25 & 1/25 & N/A \\
SFT500 / RUT & $P=16,M=32$ & 14/25 & 1/25 & N/A \\
\bottomrule
\end{tabular}
\caption{Detection counts (AB) and same-model controls across $R=25$ audits on controlled Qwen2-1.5B-Instruct variants. N/A denotes unavailable target-side reference banks for RUT.}
\label{tab:review-controlled}
\end{table}

\begin{figure}[!ht]
\centering
\includegraphics[width=0.8\textwidth]{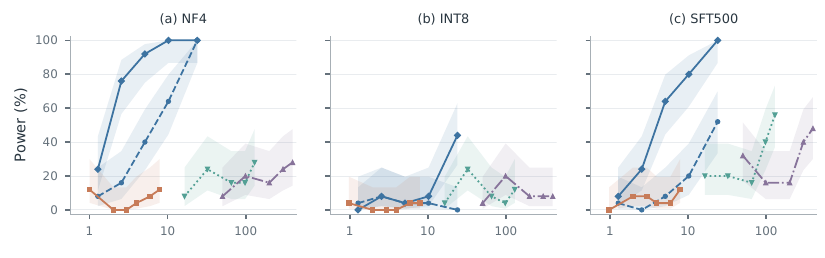}\\[3pt]
\includegraphics[width=0.8\textwidth]{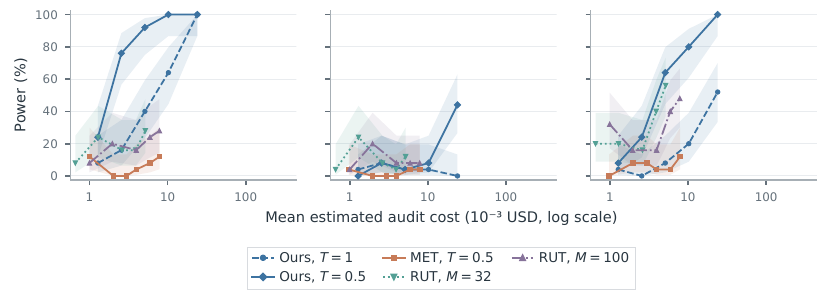}
\caption{Controlled auditing of Qwen2-1.5B-Instruct (BF16) against NF4, INT8, and SFT500 under a unified token tariff. 
Shading indicates pointwise $95\%$ Wilson intervals.}
\label{fig:review-controlled}
\end{figure} 
\end{revisionblock}

\appsection{Additional Related Work}
\label{app:additional-related-work}

\noindent\textbf{Intrusive model fingerprints.}
Intrusive methods modify training or fine-tuning so that ownership can later be verified. Representative approaches embed backdoor-like behaviors, parameter signatures, or instruction-response mappings into pretrained language models \citep{gu2022watermarking,li2023plmmark,xu2024instructional}. Follow-up work studies fingerprints compatible with parameter-efficient fine-tuning, continual training, model merging, and downstream adaptation \citep{xu2025unlocking,xu2025ctcc,yamabe2025mergeprint,tang2025towards}. Other methods improve scalability or design encrypted model-specific identifiers intended to survive common transformations \citep{nasery2025scalable,xiong2026iseal}. Semantically conditioned watermarks further broaden the space of model-side ownership mechanisms \citep{gloaguen2026llm}. These methods are valuable when the owner can alter the model before deployment. Our setting is non-intrusive: an auditor may receive only query access to an already deployed candidate and a trusted reference.

\noindent\textbf{Non-intrusive white-box model fingerprints.}
Non-intrusive white-box methods extract model-specific signals without modifying the target model. Early DNN fingerprinting methods use decision boundaries or carefully selected examples to identify a network \citep{zheng2022dnn}. LLM-oriented approaches inspect parameters, gradients, hidden representations, or attention patterns. EasyDetector~\citep{zhang2024easydetector} detects model reuse from model-level features, HuRef~\citep{zeng2024huref} constructs transferable fingerprints from hidden representations, TensorGuard~\citep{wu2025tensorguard} studies tensor-based integrity signals, REEF~\citep{zhang2025reef} compares invariant representation spaces, and AttnDiff~\citep{zhang2026attndiff} uses attention differences for fine-grained identification. Recent work also investigates intrinsic lineage and training-stage signals, including SeedPrints~\citep{tong2026seedprints} and LLM DNA~\citep{wu2026llm}. Such methods can provide rich evidence when the model is locally available, but their internal signals are unavailable for a proprietary API.

\paragraph{Concurrent work on single-token fingerprints.} 
In concurrent work, \citet{bruckner2026one} studies model verification
using single-token responses. The work thresholds the mean
Jensen-Shannon divergence and reports ROC curves and equal error rates.
We use total variation distance and calibrate each audit with a paired
permutation test at a prespecified significance level. Our cost-power
curves show the budget needed to reach a target detection power, and we
report same-model false-positive rates separately.


\section*{AI use statement}

In this work, we used generative AI tools for tasks requiring disclosure, including assistance with writing proofs, and for tasks for which disclosure is recommended, including suggesting experimental parameters, creating or editing software code, improving the readability of the manuscript, and proposing a title or keywords. We have reviewed all AI-assisted work. All code has been reviewed by a human, and every proof step and mathematical statement has been double-checked by at least one coauthor. We take responsibility for the final content of this work, including text, claims, and artifacts produced with the aid of generative AI.
\bibliography{ref}

\begin{thebibliography}{81}
\providecommand{\natexlab}[1]{#1}
\providecommand{\url}[1]{\texttt{#1}}
\expandafter\ifx\csname urlstyle\endcsname\relax
  \providecommand{\doi}[1]{doi: #1}\else
  \providecommand{\doi}{doi: \begingroup \urlstyle{rm}\Url}\fi

\bibitem[Bai et~al.(2025)Bai, Hu, Ma, Yu, Zhang, Zhang, and Zhu]{bai2025esf}
Xiaofan Bai, Pingyi Hu, Xiaojing Ma, Linchen Yu, Dongmei Zhang, Qi~Zhang, and Bin~Benjamin Zhu.
\newblock Esf: Efficient sensitive fingerprinting for black-box tamper detection of large language models.
\newblock In \emph{Findings of the Association for Computational Linguistics: ACL 2025}, pages 10477--10494, 2025.

\bibitem[Bruckner(2026)]{bruckner2026one}
Tomas Bruckner.
\newblock One token is enough: Fingerprinting and verifying large language models from single-token output distributions.
\newblock \emph{arXiv preprint arXiv:2607.10252}, 2026.

\bibitem[Cai et~al.(2025{\natexlab{a}})Cai, Yu, Shao, Wu, and Xing]{cai2025utf}
Jiacheng Cai, Jiahao Yu, Yangguang Shao, Yuhang Wu, and Xinyu Xing.
\newblock {UTF}: Under-trained tokens as fingerprints: A novel approach to {LLM} identification.
\newblock In \emph{Proceedings of the The First Workshop on LLM Security (LLMSEC)}, pages 1--6, 2025{\natexlab{a}}.

\bibitem[Cai et~al.(2025{\natexlab{b}})Cai, Shi, Zhao, and Song]{cai2025you}
Will Cai, Tianneng Shi, Xuandong Zhao, and Dawn Song.
\newblock Are you getting what you pay for? auditing model substitution in llm apis.
\newblock \emph{arXiv preprint arXiv:2504.04715}, 2025{\natexlab{b}}.

\bibitem[Canonne(2020)]{canonne2020survey}
Cl{\'e}ment~L. Canonne.
\newblock A survey on distribution testing: Your data is big. but is it blue?
\newblock \emph{Theory of Computing Graduate Surveys}, 9:\penalty0 1--100, 2020.
\newblock \doi{10.4086/toc.gs.2020.009}.

\bibitem[Cao et~al.(2026)Cao, Wang, Liu, Li, Tao, and He]{cao2026pay}
Yuhan Cao, Yu~Wang, Sitong Liu, Miao Li, Yixin Tao, and Tianxing He.
\newblock Pay for the second-best service: A game-theoretic approach against dishonest llm providers.
\newblock In \emph{Proceedings of the ACM Web Conference 2026}, pages 249--260, 2026.

\bibitem[Chan et~al.(2014)Chan, Diakonikolas, Valiant, and Valiant]{chan2014optimal}
Siu-On Chan, Ilias Diakonikolas, Paul Valiant, and Gregory Valiant.
\newblock Optimal algorithms for testing closeness of discrete distributions.
\newblock In \emph{Proceedings of the twenty-fifth annual ACM-SIAM symposium on Discrete algorithms (SODA)}, pages 1193--1203. SIAM, 2014.

\bibitem[Chauvin et~al.(2026)Chauvin, Lalanne, Merrer, Loubes, Ta{\"\i}ani, and Tredan]{chauvin2026token}
Timoth{\'e}e Chauvin, Cl{\'e}ment Lalanne, Erwan~Le Merrer, Jean-Michel Loubes, Fran{\c{c}}ois Ta{\"\i}ani, and Gilles Tredan.
\newblock Token-efficient change detection in llm apis.
\newblock In \emph{ICML}, 2026.

\bibitem[Chen et~al.(2024)Chen, Zaharia, and Zou]{chen2024frugalgpt}
Lingjiao Chen, Matei Zaharia, and James Zou.
\newblock Frugal{GPT}: How to use large language models while reducing cost and improving performance.
\newblock \emph{Transactions on Machine Learning Research}, 2024.
\newblock ISSN 2835-8856.
\newblock Featured Certification.

\bibitem[Chen et~al.(2021)Chen, Tworek, Jun, Yuan, Pinto, Kaplan, Edwards, Burda, Joseph, Brockman, et~al.]{chen2021evaluating}
Mark Chen, Jerry Tworek, Heewoo Jun, Qiming Yuan, Henrique Ponde De~Oliveira Pinto, Jared Kaplan, Harri Edwards, Yuri Burda, Nicholas Joseph, Greg Brockman, et~al.
\newblock Evaluating large language models trained on code.
\newblock \emph{arXiv preprint arXiv:2107.03374}, 2021.

\bibitem[Chiang et~al.(2024)Chiang, Zheng, Sheng, Angelopoulos, Li, Li, Zhu, Zhang, Jordan, Gonzalez, et~al.]{chiang2024chatbot}
Wei-Lin Chiang, Lianmin Zheng, Ying Sheng, Anastasios~Nikolas Angelopoulos, Tianle Li, Dacheng Li, Banghua Zhu, Hao Zhang, Michael Jordan, Joseph~E Gonzalez, et~al.
\newblock Chatbot arena: An open platform for evaluating llms by human preference.
\newblock In \emph{International Conference on Machine Learning}, pages 8359--8388. PMLR, 2024.

\bibitem[Edelman et~al.(2022)Edelman, Goel, Kakade, and Zhang]{edelman2022inductive}
Benjamin~L Edelman, Surbhi Goel, Sham Kakade, and Cyril Zhang.
\newblock Inductive biases and variable creation in self-attention mechanisms.
\newblock In \emph{International Conference on Machine Learning}, pages 5793--5831. PMLR, 2022.

\bibitem[Fu et~al.(2023)Fu, Guo, Bai, and Mei]{fu2023can}
Hengyu Fu, Tianyu Guo, Yu~Bai, and Song Mei.
\newblock What can a single attention layer learn? a study through the random features lens.
\newblock \emph{Advances in Neural Information Processing Systems}, 36:\penalty0 11912--11951, 2023.

\bibitem[Gao et~al.(2025)Gao, Liang, and Guestrin]{gao2025model}
Irena Gao, Percy Liang, and Carlos Guestrin.
\newblock Model equality testing: Which model is this api serving?
\newblock In \emph{International Conference on Learning Representations}, volume 2025, pages 86369--86382, 2025.

\bibitem[{Gemma Team}(2025)]{gemmateam2025gemma3}
{Gemma Team}.
\newblock {Gemma 3} technical report.
\newblock \emph{arXiv preprint arXiv:2503.19786}, 2025.
\newblock URL \url{https://arxiv.org/abs/2503.19786}.

\bibitem[Gloaguen et~al.(2026)Gloaguen, Staab, Jovanovi{\'c}, and Vechev]{gloaguen2026llm}
Thibaud Gloaguen, Robin Staab, Nikola Jovanovi{\'c}, and Martin Vechev.
\newblock {LLM} fingerprinting via semantically conditioned watermarks.
\newblock In \emph{The Fourteenth International Conference on Learning Representations}, 2026.

\bibitem[Grattafiori et~al.(2024)]{grattafiori2024llama3}
Aaron Grattafiori et~al.
\newblock The llama 3 herd of models.
\newblock \emph{arXiv preprint arXiv:2407.21783}, 2024.
\newblock URL \url{https://arxiv.org/abs/2407.21783}.

\bibitem[Gu et~al.(2022)Gu, Huang, Zheng, Chang, and Hsieh]{gu2022watermarking}
Chenxi Gu, Chengsong Huang, Xiaoqing Zheng, Kai-Wei Chang, and Cho-Jui Hsieh.
\newblock Watermarking pre-trained language models with backdooring.
\newblock \emph{arXiv preprint arXiv:2210.07543}, 2022.

\bibitem[Gubri et~al.(2024)Gubri, Ulmer, Lee, Yun, and Oh]{gubri2024trap}
Martin Gubri, Dennis Ulmer, Hwaran Lee, Sangdoo Yun, and Seong~Joon Oh.
\newblock Trap: Targeted random adversarial prompt honeypot for black-box identification.
\newblock In \emph{Findings of the Association for Computational Linguistics: ACL 2024}, pages 11496--11517, 2024.

\bibitem[Hu et~al.(2025)Hu, Bai, Ma, He, Zhang, and Zhu]{hu2025resf}
Pingyi Hu, Xiaofan Bai, Xiaojing Ma, Chaoxiang He, Dongmei Zhang, and Bin~Benjamin Zhu.
\newblock Resf: Regularized-entropy-sensitive fingerprinting for black-box tamper detection of large language models.
\newblock In \emph{Proceedings of the 2025 Conference on Empirical Methods in Natural Language Processing}, pages 4889--4903, 2025.

\bibitem[Huang et~al.(2026)Huang, Wang, Ning, Fan, Wang, Yin, and Li]{huang2026towards}
Jiani Huang, Shijie Wang, Liang-bo Ning, Wenqi Fan, Shuaiqiang Wang, Dawei Yin, and Qing Li.
\newblock Towards next-generation recommender systems: A benchmark for personalized recommendation assistant with llms.
\newblock In \emph{The ACM International Conference on Web Search and Data Mining (WSDM)}, 2026.

\bibitem[Huang et~al.(2024)Huang, Liang, and Yang]{huang2024non}
Ruiquan Huang, Yingbin Liang, and Jing Yang.
\newblock Non-asymptotic convergence of training transformers for next-token prediction.
\newblock \emph{Advances in Neural Information Processing Systems}, 37:\penalty0 80634--80673, 2024.

\bibitem[Ildiz et~al.(2024)Ildiz, Huang, Li, Rawat, and Oymak]{ildiz2024from}
Muhammed~Emrullah Ildiz, Yixiao Huang, Yingcong Li, Ankit~Singh Rawat, and Samet Oymak.
\newblock From self-attention to {M}arkov models: Unveiling the dynamics of generative transformers.
\newblock In \emph{Proceedings of the 41st International Conference on Machine Learning}, pages 20955--20982, 2024.

\bibitem[Jiang et~al.(2025)Jiang, Hao, Cho, Li, Yuan, Chen, Ungar, Taylor, and Roth]{jiang2025know}
Bowen Jiang, Zhuoqun Hao, Young~Min Cho, Bryan Li, Yuan Yuan, Sihao Chen, Lyle Ungar, Camillo~Jose Taylor, and Dan Roth.
\newblock Know me, respond to me: Benchmarking {LLM}s for dynamic user profiling and personalized responses at scale.
\newblock In \emph{Second Conference on Language Modeling}, 2025.
\newblock URL \url{https://openreview.net/forum?id=6ox8XZGOqP}.

\bibitem[Jin et~al.(2024)Jin, Zhang, Shi, Lou, and Hou]{jin2024proflingo}
Heng Jin, Chaoyu Zhang, Shanghao Shi, Wenjing Lou, and Y~Thomas Hou.
\newblock Proflingo: A fingerprinting-based intellectual property protection scheme for large language models.
\newblock In \emph{2024 IEEE Conference on Communications and Network Security (CNS)}, pages 1--9. IEEE, 2024.

\bibitem[Karvonen et~al.(2025)Karvonen, Reuter, Rinberg, Marks, Garriga-Alonso, and Warr]{karvonen2025difr}
Adam Karvonen, Daniel Reuter, Roy Rinberg, Luke Marks, Adri{\`a} Garriga-Alonso, and Keri Warr.
\newblock Difr: Inference verification despite nondeterminism.
\newblock \emph{arXiv preprint arXiv:2511.20621}, 2025.

\bibitem[Kuditipudi et~al.(2025)Kuditipudi, Huang, Zhu, Yang, Potts, and Liang]{kuditipudi2025blackbox}
Rohith Kuditipudi, Jing Huang, Sally Zhu, Diyi Yang, Christopher Potts, and Percy Liang.
\newblock Blackbox model provenance via palimpsestic membership inference.
\newblock In \emph{The Thirty-ninth Annual Conference on Neural Information Processing Systems}, 2025.

\bibitem[Kung et~al.(2023)Kung, Cheatham, Medenilla, Sillos, De~Leon, Elepa{\~n}o, Madriaga, Aggabao, Diaz-Candido, Maningo, et~al.]{kung2023performance}
Tiffany~H Kung, Morgan Cheatham, Arielle Medenilla, Czarina Sillos, Lorie De~Leon, Camille Elepa{\~n}o, Maria Madriaga, Rimel Aggabao, Giezel Diaz-Candido, James Maningo, et~al.
\newblock Performance of chatgpt on usmle: potential for ai-assisted medical education using large language models.
\newblock \emph{PLoS digital health}, 2\penalty0 (2):\penalty0 e0000198, 2023.

\bibitem[Kurian et~al.(2025)Kurian, Holland, and Oesch]{kurian2025attacks}
Kevin Kurian, Ethan Holland, and Sean Oesch.
\newblock Attacks and defenses against llm fingerprinting.
\newblock \emph{arXiv preprint arXiv:2508.09021}, 2025.

\bibitem[Lam et~al.(2022)Lam, Gordon, Metaxa, Hancock, Landay, and Bernstein]{lam2022end}
Michelle~S Lam, Mitchell~L Gordon, Dana{\"e} Metaxa, Jeffrey~T Hancock, James~A Landay, and Michael~S Bernstein.
\newblock End-user audits: A system empowering communities to lead large-scale investigations of harmful algorithmic behavior.
\newblock \emph{proceedings of the ACM on Human-Computer Interaction}, 6\penalty0 (CSCW2):\penalty0 1--34, 2022.

\bibitem[Li et~al.(2023)Li, Cheng, Li, Du, Zhao, and Liu]{li2023plmmark}
Peixuan Li, Pengzhou Cheng, Fangqi Li, Wei Du, Haodong Zhao, and Gongshen Liu.
\newblock Plmmark: a secure and robust black-box watermarking framework for pre-trained language models.
\newblock In \emph{Proceedings of the AAAI Conference on Artificial Intelligence}, volume~37, pages 14991--14999, 2023.

\bibitem[Li et~al.(2024)Li, Huang, Ildiz, Rawat, and Oymak]{li2024mechanics}
Yingcong Li, Yixiao Huang, Muhammed~E Ildiz, Ankit~Singh Rawat, and Samet Oymak.
\newblock Mechanics of next token prediction with self-attention.
\newblock In \emph{International Conference on Artificial Intelligence and Statistics}, pages 685--693. PMLR, 2024.

\bibitem[Li et~al.(2022)Li, Choi, Chung, Kushman, Schrittwieser, Leblond, Eccles, Keeling, Gimeno, Dal~Lago, et~al.]{li2022competition}
Yujia Li, David Choi, Junyoung Chung, Nate Kushman, Julian Schrittwieser, R{\'e}mi Leblond, Tom Eccles, James Keeling, Felix Gimeno, Agustin Dal~Lago, et~al.
\newblock Competition-level code generation with alphacode.
\newblock \emph{Science}, 378\penalty0 (6624):\penalty0 1092--1097, 2022.

\bibitem[Liang et~al.(2023)Liang, Bommasani, Lee, Tsipras, Soylu, Yasunaga, Zhang, Narayanan, Wu, Kumar, Newman, Yuan, Yan, Zhang, Cosgrove, Manning, Re, Acosta-Navas, Hudson, Zelikman, Durmus, Ladhak, Rong, Ren, Yao, WANG, Santhanam, Orr, Zheng, Yuksekgonul, Suzgun, Kim, Guha, Chatterji, Khattab, Henderson, Huang, Chi, Xie, Santurkar, Ganguli, Hashimoto, Icard, Zhang, Chaudhary, Wang, Li, Mai, Zhang, and Koreeda]{liang2023holistic}
Percy Liang, Rishi Bommasani, Tony Lee, Dimitris Tsipras, Dilara Soylu, Michihiro Yasunaga, Yian Zhang, Deepak Narayanan, Yuhuai Wu, Ananya Kumar, Benjamin Newman, Binhang Yuan, Bobby Yan, Ce~Zhang, Christian Cosgrove, Christopher~D Manning, Christopher Re, Diana Acosta-Navas, Drew~A. Hudson, Eric Zelikman, Esin Durmus, Faisal Ladhak, Frieda Rong, Hongyu Ren, Huaxiu Yao, Jue WANG, Keshav Santhanam, Laurel Orr, Lucia Zheng, Mert Yuksekgonul, Mirac Suzgun, Nathan Kim, Neel Guha, Niladri~S. Chatterji, Omar Khattab, Peter Henderson, Qian Huang, Ryan~Andrew Chi, Sang~Michael Xie, Shibani Santurkar, Surya Ganguli, Tatsunori Hashimoto, Thomas Icard, Tianyi Zhang, Vishrav Chaudhary, William Wang, Xuechen Li, Yifan Mai, Yuhui Zhang, and Yuta Koreeda.
\newblock Holistic evaluation of language models.
\newblock \emph{Transactions on Machine Learning Research}, 2023.
\newblock ISSN 2835-8856.

\bibitem[Lin et~al.(2024)Lin, Wang, Li, Yang, Feng, Wei, and Chua]{lin2024data}
Xinyu Lin, Wenjie Wang, Yongqi Li, Shuo Yang, Fuli Feng, Yinwei Wei, and Tat-Seng Chua.
\newblock Data-efficient fine-tuning for llm-based recommendation.
\newblock In \emph{Proceedings of the 47th international ACM SIGIR conference on research and development in information retrieval}, pages 365--374, 2024.

\bibitem[McGovern et~al.(2025)McGovern, Stureborg, Suhara, and Alikaniotis]{mcgovern2025your}
Hope~Elizabeth McGovern, Rickard Stureborg, Yoshi Suhara, and Dimitris Alikaniotis.
\newblock Your large language models are leaving fingerprints.
\newblock In \emph{Proceedings of the 1st Workshop on GenAI Content Detection (GenAIDetect)}, pages 85--95, 2025.

\bibitem[Nasery et~al.(2025{\natexlab{a}})Nasery, Contente, Kaz, Viswanath, and Oh]{nasery2025robust}
Anshul Nasery, Edoardo Contente, Alkin Kaz, Pramod Viswanath, and Sewoong Oh.
\newblock Are robust llm fingerprints adversarially robust?
\newblock \emph{arXiv preprint arXiv:2509.26598}, 2025{\natexlab{a}}.

\bibitem[Nasery et~al.(2025{\natexlab{b}})Nasery, Hayase, Brooks, Sheng, Tyagi, Viswanath, and Oh]{nasery2025scalable}
Anshul Nasery, Jonathan Hayase, Creston Brooks, Peiyao Sheng, Himanshu Tyagi, Pramod Viswanath, and Sewoong Oh.
\newblock Scalable fingerprinting of large language models.
\newblock In \emph{The Thirty-ninth Annual Conference on Neural Information Processing Systems}, 2025{\natexlab{b}}.

\bibitem[Nikolic et~al.(2025)Nikolic, Baluta, and Saxena]{nikolic2025model}
Ivica Nikolic, Teodora Baluta, and Prateek Saxena.
\newblock Model provenance testing for large language models.
\newblock In \emph{The Thirty-ninth Annual Conference on Neural Information Processing Systems}, 2025.

\bibitem[Pasquini et~al.(2025)Pasquini, Kornaropoulos, and Ateniese]{pasquini2025llmmap}
Dario Pasquini, Evgenios~M. Kornaropoulos, and Giuseppe Ateniese.
\newblock {LLMmap}: Fingerprinting for large language models.
\newblock In \emph{USENIX Security Symposium}, 2025.

\bibitem[Ren et~al.(2025)Ren, Li, Li, Qian, and Zhang]{ren2025cotsrf}
Zhenzhen Ren, GuoBiao Li, Sheng Li, Zhenxing Qian, and Xinpeng Zhang.
\newblock Cotsrf: Utilize chain of thought as stealthy and robust fingerprint of large language models.
\newblock \emph{arXiv preprint arXiv:2505.16785}, 2025.

\bibitem[Shao et~al.(2025)Shao, Li, He, Yao, Yang, Tao, and Qin]{shao2025sok}
Shuo Shao, Yiming Li, Yu~He, Hongwei Yao, Wenyuan Yang, Dacheng Tao, and Zhan Qin.
\newblock Sok: Large language model copyright auditing via fingerprinting.
\newblock \emph{arXiv preprint arXiv:2508.19843}, 2025.

\bibitem[Shao et~al.(2026)Shao, Li, Yao, Chen, Yang, and Qin]{shao2026reading}
Shuo Shao, Yiming Li, Hongwei Yao, Yifei Chen, Yuchen Yang, and Zhan Qin.
\newblock Reading between the lines: Towards reliable black-box llm fingerprinting via zeroth-order gradient estimation.
\newblock In \emph{Proceedings of the ACM Web Conference 2026}, pages 2637--2648, 2026.

\bibitem[Shen et~al.(2021)Shen, DeVos, Eslami, and Holstein]{shen2021everyday}
Hong Shen, Alicia DeVos, Motahhare Eslami, and Kenneth Holstein.
\newblock Everyday algorithm auditing: Understanding the power of everyday users in surfacing harmful algorithmic behaviors.
\newblock \emph{Proceedings of the ACM on Human-Computer Interaction}, 5\penalty0 (CSCW2):\penalty0 1--29, 2021.

\bibitem[Shinn et~al.(2023)Shinn, Cassano, Gopinath, Narasimhan, and Yao]{shinn2023reflexion}
Noah Shinn, Federico Cassano, Ashwin Gopinath, Karthik Narasimhan, and Shunyu Yao.
\newblock Reflexion: Language agents with verbal reinforcement learning.
\newblock \emph{Advances in neural information processing systems}, 36:\penalty0 8634--8652, 2023.

\bibitem[Singhal et~al.(2023)Singhal, Azizi, Tu, Mahdavi, Wei, Chung, Scales, Tanwani, Cole-Lewis, Pfohl, et~al.]{singhal2023large}
Karan Singhal, Shekoofeh Azizi, Tao Tu, S~Sara Mahdavi, Jason Wei, Hyung~Won Chung, Nathan Scales, Ajay Tanwani, Heather Cole-Lewis, Stephen Pfohl, et~al.
\newblock Large language models encode clinical knowledge.
\newblock \emph{Nature}, 620\penalty0 (7972):\penalty0 172--180, 2023.

\bibitem[Sun et~al.(2025{\natexlab{a}})Sun, Wang, Tian, Liu, Shen, He, He, Ye, Wang, and Li]{sun2025coin}
Guoheng Sun, Ziyao Wang, Bowei Tian, Meng Liu, Zheyu Shen, Shwai He, Yexiao He, Wanghao Ye, Yiting Wang, and Ang Li.
\newblock Coin: Counting the invisible reasoning tokens in commercial opaque llm apis.
\newblock \emph{arXiv preprint arXiv:2505.13778}, 2025{\natexlab{a}}.

\bibitem[Sun et~al.(2026)Sun, Wang, Zhao, Tian, Shen, He, Xing, and Li]{sun2025invisible}
Guoheng Sun, Ziyao Wang, Xuandong Zhao, Bowei Tian, Zheyu Shen, Yexiao He, Jinming Xing, and Ang Li.
\newblock Position: Invisible tokens, visible bills: The urgent need to audit hidden operations in opaque llm services.
\newblock In \emph{Forty-third International Conference on Machine Learning (ICML) Position Paper Track}, 2026.

\bibitem[Sun et~al.(2025{\natexlab{b}})Sun, Yin, Xu, Kolter, and Liu]{sun2025idiosyncrasies}
Mingjie Sun, Yida Yin, Zhiqiu Xu, J~Zico Kolter, and Zhuang Liu.
\newblock Idiosyncrasies in large language models.
\newblock In \emph{International Conference on Machine Learning}, pages 57854--57885. PMLR, 2025{\natexlab{b}}.

\bibitem[Tang et~al.(2025)Tang, Chen, Xue, and Zhang]{tang2025towards}
Ling Tang, YueFeng Chen, Hui Xue, and Quanshi Zhang.
\newblock Towards the resistance of neural network fingerprinting to fine-tuning.
\newblock In \emph{The Thirty-ninth Annual Conference on Neural Information Processing Systems}, 2025.

\bibitem[Tian et~al.(2023)Tian, Wang, Chen, and Du]{tian2023scan}
Yuandong Tian, Yiping Wang, Beidi Chen, and Simon Du.
\newblock Scan and snap: Understanding training dynamics and token composition in 1-layer transformer.
\newblock \emph{Advances in neural information processing systems}, 36:\penalty0 71911--71947, 2023.

\bibitem[Tong et~al.(2026)Tong, Wang, Li, Kawaguchi, and Hu]{tong2026seedprints}
Yao Tong, Haonan Wang, Siquan Li, Kenji Kawaguchi, and Tianyang Hu.
\newblock Seedprints: Fingerprints can even tell which seed your large language model was trained from.
\newblock In \emph{The Fourteenth International Conference on Learning Representations}, 2026.

\bibitem[Velasco et~al.(2026{\natexlab{a}})Velasco, Tsirtsis, and Gomez-Rodriguez]{velasco2026auditing}
Ander~Artola Velasco, Stratis Tsirtsis, and Manuel Gomez-Rodriguez.
\newblock Auditing pay-per-token in large language models.
\newblock In \emph{AISTATS}, 2026{\natexlab{a}}.

\bibitem[Velasco et~al.(2026{\natexlab{b}})Velasco, Tsirtsis, Okati, and Rodriguez]{velasco2025your}
Ander~Artola Velasco, Stratis Tsirtsis, Nastaran Okati, and Manuel~Gomez Rodriguez.
\newblock Is your {LLM} overcharging you? tokenization, transparency, and incentives.
\newblock In \emph{Forty-third International Conference on Machine Learning (ICML)}, 2026{\natexlab{b}}.

\bibitem[Wang et~al.(2025{\natexlab{a}})Wang, Chen, Yang, Al-Lawati, Tang, Liu, and Wang]{wang2025survey}
Fali Wang, Jihai Chen, Shuhua Yang, Ali Al-Lawati, Linli Tang, Hui Liu, and Suhang Wang.
\newblock A survey on collaborating small and large language models for performance, cost-effectiveness, cloud-edge privacy, and trustworthiness.
\newblock \emph{arXiv preprint arXiv:2510.13890}, 2025{\natexlab{a}}.

\bibitem[Wang et~al.(2025{\natexlab{b}})Wang, Sun, He, Shen, Tian, and Li]{wang2025predictive}
Ziyao Wang, Guoheng Sun, Yexiao He, Zheyu Shen, Bowei Tian, and Ang Li.
\newblock Predictive auditing of hidden tokens in llm apis via reasoning length estimation.
\newblock \emph{arXiv preprint arXiv:2508.00912}, 2025{\natexlab{b}}.

\bibitem[Weissman et~al.(2003)Weissman, Ordentlich, Seroussi, Verd{\'u}, and Weinberger]{weissman2003inequalities}
Tsachy Weissman, Erik Ordentlich, Gadiel Seroussi, Sergio Verd{\'u}, and Marcelo~J. Weinberger.
\newblock Inequalities for the {L1} deviation of the empirical distribution.
\newblock Technical Report HPL-2003-97 (R.1), Hewlett-Packard Laboratories, 2003.

\bibitem[Wu et~al.(2026{\natexlab{a}})Wu, Chen, Li, Fan, and Qing]{wu2026datamartagent}
Pangjing Wu, Peter~Q. Chen, Xiaodong Li, Wenqi Fan, and Li~Qing.
\newblock Datamart-agent: Llm-driven game-theoretic agent for data marketplace modeling.
\newblock In \emph{Findings of the Association for Computational Linguistics: ACL 2026}, 2026{\natexlab{a}}.

\bibitem[Wu et~al.(2025)Wu, Zhao, and Wang]{wu2025tensorguard}
Zehao Wu, Yanjie Zhao, and Haoyu Wang.
\newblock Tensorguard: Gradient-based model fingerprinting for llm similarity detection and family classification.
\newblock In \emph{2025 40th IEEE/ACM International Conference on Automated Software Engineering (ASE)}, pages 445--456. IEEE, 2025.

\bibitem[Wu et~al.(2026{\natexlab{b}})Wu, Zhao, Wang, Guo, Wang, and He]{wu2026llm}
Zhaomin Wu, Haodong Zhao, Ziyang Wang, Jizhou Guo, Qian Wang, and Bingsheng He.
\newblock {LLM} {DNA}: Tracing model evolution via functional representations.
\newblock In \emph{The Fourteenth International Conference on Learning Representations}, 2026{\natexlab{b}}.

\bibitem[Xie et~al.(2025)Xie, Jiang, Mallick, Bergerson, Hutchison, Verner, Branham, Alexander, Ross, Feng, et~al.]{xie2025marsha}
Yangxinyu Xie, Bowen Jiang, Tanwi Mallick, Joshua Bergerson, John~K Hutchison, Duane~R Verner, Jordan Branham, M~Ross Alexander, Robert~B Ross, Yan Feng, et~al.
\newblock Marsha: multi-agent rag system for hazard adaptation.
\newblock \emph{npj Climate Action}, 4\penalty0 (1):\penalty0 70, 2025.

\bibitem[Xiong et~al.(2026)Xiong, Wu, Yu, Ma, Yao, Pan, Du, and Wang]{xiong2026iseal}
Zixun Xiong, Gaoyi Wu, Qingyang Yu, Mingyu~Derek Ma, Lingfeng Yao, Miao Pan, Xiaojiang Du, and Hao Wang.
\newblock iseal: Encrypted fingerprinting for reliable llm ownership verification.
\newblock In \emph{Proceedings of the AAAI Conference on Artificial Intelligence}, volume 40:42, pages 35940--35948, 2026.

\bibitem[Xu et~al.(2024)Xu, Wang, Ma, Koh, Xiao, and Chen]{xu2024instructional}
Jiashu Xu, Fei Wang, Mingyu Ma, Pang~Wei Koh, Chaowei Xiao, and Muhao Chen.
\newblock Instructional fingerprinting of large language models.
\newblock In \emph{Proceedings of the 2024 Conference of the North American Chapter of the Association for Computational Linguistics: Human Language Technologies (Volume 1: Long Papers)}, pages 3277--3306, 2024.

\bibitem[Xu et~al.(2025{\natexlab{a}})Xu, Yan, Xu, Tong, Xu, Chen, and Han]{xu2025unlocking}
Zhenhua Xu, Zhaokun Yan, Binhan Xu, Xin Tong, Haitao Xu, Yourong Chen, and Meng Han.
\newblock Unlocking the effectiveness of lora-fp for seamless transfer implantation of fingerprints in downstream models.
\newblock In \emph{Findings of the Association for Computational Linguistics: EMNLP 2025}, pages 4302--4312, 2025{\natexlab{a}}.

\bibitem[Xu et~al.(2025{\natexlab{b}})Xu, Zhao, Yue, Tian, Lin, and Han]{xu2025ctcc}
Zhenhua Xu, Xixiang Zhao, Xubin Yue, Shengwei Tian, Changting Lin, and Meng Han.
\newblock Ctcc: A robust and stealthy fingerprinting framework for large language models via cross-turn contextual correlation backdoor.
\newblock In \emph{Proceedings of the 2025 Conference on Empirical Methods in Natural Language Processing}, pages 6978--7000, 2025{\natexlab{b}}.

\bibitem[Yamabe et~al.(2025)Yamabe, Waseda, Takahashi, and Wataoka]{yamabe2025mergeprint}
Shojiro Yamabe, Futa~Kai Waseda, Tsubasa Takahashi, and Koki Wataoka.
\newblock Mergeprint: Merge-resistant fingerprints for robust black-box ownership verification of large language models.
\newblock In \emph{Proceedings of the 63rd Annual Meeting of the Association for Computational Linguistics (Volume 1: Long Papers)}, pages 6894--6916, 2025.

\bibitem[Yan et~al.(2026)Yan, Tang, Yan, and Dai]{yan2026duffin}
Yuliang Yan, Haochun Tang, Shuo Yan, and Enyan Dai.
\newblock Duffin: A dual-level fingerprinting framework for llms ip protection.
\newblock In \emph{Findings of the Association for Computational Linguistics: EACL 2026}, pages 5168--5184, 2026.

\bibitem[Yang et~al.(2025{\natexlab{a}})]{yang2025qwen3}
An~Yang et~al.
\newblock {Qwen3} technical report.
\newblock \emph{arXiv preprint arXiv:2505.09388}, 2025{\natexlab{a}}.
\newblock URL \url{https://arxiv.org/abs/2505.09388}.

\bibitem[Yang et~al.(2025{\natexlab{b}})Yang, Wu, Shen, Dai, Backes, and Zhang]{yang2025challenge}
Ziqing Yang, Yixin Wu, Yun Shen, Wei Dai, Michael Backes, and Yang Zhang.
\newblock The challenge of identifying the origin of black-box large language models.
\newblock \emph{arXiv preprint arXiv:2503.04332}, 2025{\natexlab{b}}.

\bibitem[Yao et~al.(2023)Yao, Zhao, Yu, Du, Shafran, Narasimhan, and Cao]{yao2023react}
Shunyu Yao, Jeffrey Zhao, Dian Yu, Nan Du, Izhak Shafran, Karthik~R Narasimhan, and Yuan Cao.
\newblock React: Synergizing reasoning and acting in language models.
\newblock In \emph{The Eleventh International Conference on Learning Representations}, 2023.

\bibitem[Zang et~al.(2025)Zang, Meng, Chen, Cong, Yaxing, Qi, Li, and Guo]{zang2025errortrace}
Chuanchao Zang, Xiangtao Meng, Wenyu Chen, Tianshuo Cong, Zha Yaxing, Dong Qi, Zheng Li, and Shanqing Guo.
\newblock Errortrace: A black-box traceability mechanism based on model family error space.
\newblock In \emph{The Thirty-ninth Annual Conference on Neural Information Processing Systems}, 2025.

\bibitem[Zeng et~al.(2024)Zeng, Wang, Hu, Xu, Zhou, Wang, Yu, and Lin]{zeng2024huref}
Boyi Zeng, Lizheng Wang, Yuncong Hu, Yi~Xu, Chenghu Zhou, Xinbing Wang, Yu~Yu, and Zhouhan Lin.
\newblock Huref: Human-readable fingerprint for large language models.
\newblock \emph{Advances in Neural Information Processing Systems}, 37:\penalty0 126332--126362, 2024.

\bibitem[Zhang et~al.(2026{\natexlab{a}})Zhang, Xu, Li, Sheng, Kong, and Han]{zhang2026attndiff}
Haobo Zhang, Zhenhua Xu, Junxian Li, Shangfeng Sheng, Dezhang Kong, and Meng Han.
\newblock Attndiff: Attention-based differential fingerprinting for large language models.
\newblock In \emph{ACL}, 2026{\natexlab{a}}.

\bibitem[Zhang et~al.(2024{\natexlab{a}})Zhang, Xue, Fan, Xu, Li, Pei, and Liu]{zhang2024linear}
Jiahao Zhang, Rui Xue, Wenqi Fan, Xin Xu, Qing Li, Jian Pei, and Xiaorui Liu.
\newblock Linear-time graph neural networks for scalable recommendations.
\newblock In \emph{Proceedings of the ACM web conference 2024}, pages 3533--3544, 2024{\natexlab{a}}.

\bibitem[Zhang et~al.(2026{\natexlab{b}})Zhang, Li, and Wang]{zhang2026pro}
Jiahao Zhang, Xiuyu Li, and Suhang Wang.
\newblock Your {Pro} {LLM} subscription may actually be {Free}: Exposing fingerprint spoofing risks in {LLM} inference services.
\newblock \emph{arXiv preprint arXiv:2606.16100}, 2026{\natexlab{b}}.
\newblock URL \url{https://arxiv.org/abs/2606.16100}.

\bibitem[Zhang et~al.(2024{\natexlab{b}})Zhang, Li, Fei, Li, and Zhu]{zhang2024easydetector}
Jie Zhang, Jiayuan Li, Haiqiang Fei, Lun Li, and Hongsong Zhu.
\newblock Easydetector: Using linear probe to detect the provenance of large language models.
\newblock In \emph{2024 IEEE 23rd International Conference on Trust, Security and Privacy in Computing and Communications (TrustCom)}, pages 2410--2417. IEEE, 2024{\natexlab{b}}.

\bibitem[Zhang et~al.(2025)Zhang, Liu, Qian, Zhang, Liu, Qiao, and Shao]{zhang2025reef}
Jie Zhang, Dongrui Liu, Chen Qian, Linfeng Zhang, Yong Liu, Yu~Qiao, and Jing Shao.
\newblock {REEF}: Representation encoding fingerprints for large language models.
\newblock In \emph{The Thirteenth International Conference on Learning Representations}, 2025.

\bibitem[Zhang et~al.(2026{\natexlab{c}})Zhang, Jiang, Chen, Backes, Shen, and Zhang]{zhang2026shadowapis}
Yage Zhang, Yukun Jiang, Zeyuan Chen, Michael Backes, Xinyue Shen, and Yang Zhang.
\newblock Real money, fake models: Deceptive model claims in shadow {API}s.
\newblock \emph{arXiv preprint arXiv:2603.01919}, 2026{\natexlab{c}}.

\bibitem[Zhang et~al.(2026{\natexlab{d}})Zhang, Wang, Chen, Wang, Zhang, Gong, Zhou, Wang, Sun, Liu, et~al.]{zhang2026resource}
Yuanhe Zhang, Xinyue Wang, Zhican Chen, Weiliu Wang, Zilu Zhang, Zhengshuo Gong, Zhenhong Zhou, Kun Wang, Li~Sun, Yang Liu, et~al.
\newblock Resource consumption threats in large language models.
\newblock \emph{arXiv preprint arXiv:2603.16068}, 2026{\natexlab{d}}.

\bibitem[Zheng et~al.(2022)Zheng, Wang, and Chang]{zheng2022dnn}
Yue Zheng, Si~Wang, and Chip-Hong Chang.
\newblock A dnn fingerprint for non-repudiable model ownership identification and piracy detection.
\newblock \emph{IEEE Transactions on Information Forensics and Security}, 17:\penalty0 2977--2989, 2022.

\bibitem[Zhu et~al.(2026)Zhu, Ye, Qiu, Zhu, Tan, Mannan, Michala, Popa, and Neiswanger]{zhu2026auditing}
Xiaoyuan Zhu, Yaowen Ye, Tianyi~Alex Qiu, Hanlin Zhu, Sijun Tan, Ajraf Mannan, Jonathan Michala, Raluca~Ada Popa, and Willie Neiswanger.
\newblock Auditing black-box {LLM} {API}s with a rank-based uniformity test.
\newblock In \emph{The Fourteenth International Conference on Learning Representations}, 2026.
\newblock URL \url{https://openreview.net/forum?id=PSIe9mmF7a}.

\end{thebibliography}
\bibliographystyle{plainnat}

\end{document}